\PassOptionsToPackage{table}{xcolor}
\documentclass[]{wechat}

\usepackage{amsmath,amsfonts,bm}

\def\eqref#1{equation~\ref{#1}}

\def\1{\bm{1}}

\DeclareMathAlphabet{\mathsfit}{\encodingdefault}{\sfdefault}{m}{sl}
\SetMathAlphabet{\mathsfit}{bold}{\encodingdefault}{\sfdefault}{bx}{n}

\usepackage{url}
\usepackage{threeparttable}
\usepackage[bottom]{footmisc}
\newfontfamily\zhfont{AppendixSong.ttf}[BoldFont=AppendixSong.ttf]
\DeclareRobustCommand{\zh}[1]{{\zhfont\XeTeXlinebreaklocale "zh"\relax #1}}

\usepackage{amsmath,amssymb}
\usepackage{booktabs}
\usepackage{tabularx}
\usepackage{array}
\usepackage{graphicx}
\usepackage{longtable}
\usepackage[hypcap=false]{caption}
\usepackage{placeins}
\graphicspath{{figures/}{figs/}}

\newcommand{\bench}{AS1Bench}
\newcommand{\choice}{\textsc{Choice}}
\newcommand{\noul}{\textsc{Noul}}
\newcommand{\score}{\textsc{Score}}

\newcolumntype{Y}{>{\centering\arraybackslash}X}
\newcolumntype{L}{>{\raggedright\arraybackslash}X}

\title{\bench{}: Evaluating System-One Decisions Across the Agent Lifecycle}
\author{%
\fontsize{11.2pt}{13.2pt}\selectfont
\centerline{%
   Zifei Shan$^{*}$, Yao Zhou$^{*}$, Haolin Yan, Dahai Peng, Lifan Zhao,
   Jizhan Fang, Qian Chen
}
\vspace{6pt}
\centerline{%
   \mdseries WeChat, Tencent
}
\vspace{-24pt}
}

\vspace{-15pt}
\abstract{
Agentic systems make numerous local decisions throughout execution, such as skill selection, memory relevance, rubric grading, response verification, and safety checks. The rise of System-One decision models opens new opportunities for agents in both efficiency and effectiveness, but an agent-native benchmark spanning this entire lifecycle is missing. We present \textbf{\bench{}}, a benchmark organized around the agent lifecycle with a common interface. The benchmark contains 15{,}696 text items across 8 domains and 80 tasks, with each item typed as categorical selection, binary judgment, or ordinal scoring. The tasks are adapted from established benchmarks, generated from programmatic rules, or extracted from agent trajectories and open-environment rollouts. For dataset quality control, we use two frontier language models to verify items through unanimous agreement, enforcing three-way agreement with reference labels where available. We evaluate 18 open-weight and proprietary decision models, with aggregate accuracy ranging from 44.3\% to 76.2\% with substantial headroom across both open and proprietary systems.
Seventeen of the 18 decision models score lower on agent-native items than on adapted items, with the gap concentrated in long-trajectory completion verification. Multi-step failure localization and execution reflection triggering also remain key bottlenecks.
At four matched parameter scales from 2B to 27B, the strongest dedicated decision model exceeds the corresponding direct-output Qwen3.5 judge by 6.0--8.3 percentage points.
We release the benchmark, predictions, and scoring code to support evaluation of System-One models for agents.
}
\date{\today}
\checkdata[Dataset]{\url{https://huggingface.co/datasets/tencent/AS1Bench}}

\begin{document}
\maketitle

\begingroup
\renewcommand{\thefootnote}{}
\NoHyper
\footnotetext{\scriptsize
$^{*}$Equal contribution.
}
\endNoHyper
\endgroup

\section{Introduction}
\label{sec:introduction}

An agentic system makes numerous local decisions throughout its execution.
Within the lifecycle of a modern agent: during planning, it retrieves memories, assesses evidence relevance, selects tools or skills, and enforces safety constraints; during execution, it interprets environmental observations, filters noisy feedback, and triggers reflection; upon completion, it grades outputs, verifies rubric compliance, and attributes failures.
While accurate local decisions are widely assumed to support effective execution \citep{cobbe2021gsm8k,lightman2024verify}, long-horizon interactions often suffer from compounding errors: a sequence of locally plausible judgments can still derail the entire trajectory once an isolated error propagates \citep{yao2025taubench,duan2026decision}.
Crucially, a single end-to-end task score entangles planning, execution, and trajectory drift, failing to identify \emph{which} component decision triggered the failure.
A dedicated benchmark isolating component decisions across the agent lifecycle is therefore critical to decouple these cascading effects, establishing which decisions current systems can reliably trust and which remain critical bottlenecks.

\begin{figure*}[t]
\centering
\includegraphics[width=\textwidth]{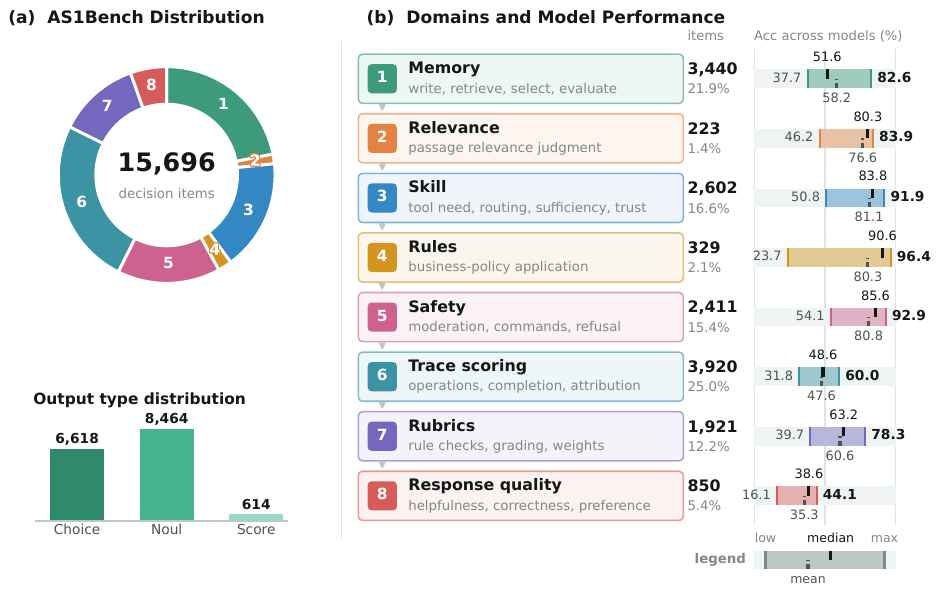}
\caption{\bench{}. \textbf{(a)} The 15{,}696 evaluated items across the eight capability domains, and the orthogonal split by output primitive (\choice{}, binary \noul{}, and \score{}). \textbf{(b)} The same eight domains in agent-lifecycle order, each with its item count and the accuracy range over all 18 decision models. The number on each wedge keys to the matching domain in (b).}
\label{fig:overview}
\end{figure*}

The emergence of \emph{System-One models}, also termed decision models, presents a compelling approach to executing these local decisions efficiently \citep{typesafejev,mapikadecider4b,layamodel}.
Decision models expose a compact interface that directly maps an observed state and prompt to a discrete chosen candidate, a binary judgment, or an ordinal rating.
As they bypass autoregressive chain-of-thought generation, they require only minimal forward passes.
Beyond operational efficiency, dedicated decision models are hypothesized to eventually achieve higher local accuracy than general-purpose models.
Evaluating this compact decision interface directly, instead of inferring its quality solely from full-agent execution success, is essential to test whether efficiency comes at the cost of accuracy.

Existing benchmarks fail to provide a view under this unified interface through the agent's lifecycle.
General language evaluations measure broad semantic knowledge instead of operational agent behavior \citep{wang2018glue,hendrycks2021mmlu}; interactive benchmarks report only coarse end-to-end task completion \citep{liu2024agentbench}; isolated subsystem evaluations target individual capabilities such as tool selection or memory retrieval in isolation \citep{patil2025bfcl,longmemeval,memoryagentbench}; and recent typed decision-model suites draw their items from standalone corpora or synthetic documents, not from agent execution trajectories \citep{decisionindex,aadecisionindex,decisionbench}.
None of these benchmarks systematically evaluates the same model across the full sequence of operational decisions an agent faces from initialization to termination.

We introduce \textbf{\bench{}} (\textbf{A}gent \textbf{S}ystem \textbf{One} \textbf{Bench}mark), structured around the agent lifecycle across eight capability domains (Figure~\ref{fig:overview}): \emph{Memory}, \emph{Relevance}, \emph{Skill}, \emph{Rules}, \emph{Safety}, \emph{Trace scoring}, \emph{Rubrics}, and \emph{Response quality}.
The benchmark comprises 15{,}696 items across 80 tasks, of which 4{,}287 are agent-native: extracted from agent trajectories and open-environment rollouts, with references grounded directly in environment verifiers, observed outputs, or failure annotations.
Our inclusion criterion focuses on a decision's functional role in agent execution, retaining gating decisions such as retrieval relevance and input moderation while excluding static trivia, open-ended prose rewriting, and ungrounded semantic similarity.
Every item is cast into one of three structured output types following the System-One interface convention: \choice{} for categorical selection, \noul{} for binary yes/no judgment, or \score{} for ordinal rating, enabling consistent exact-match evaluation across all eight domains.

The benchmark items are constructed from three complementary sources under a uniform evaluation protocol.
First, we adapt established benchmarks into explicit operational decision roles and generate cases from programmatic rules, covering memory lifecycle operations, passage relevance, tool choice, safety boundaries, and rubric compliance.
Second, we extract verifier- and execution-grounded decisions from $\tau^2$-bench and the Harbor evaluation framework, spanning trajectory completion, error categorization, read-window checks, and artifact rule verification.
Third, we derive failure-attribution and execution-stage decisions (retry comparison, termination, and reflection triggering) from publicly available multi-agent and terminal-agent traces.
For dataset quality control, two frontier language models independently verify each candidate against its state. Across 96.2\% of items, we require three-way agreement with the reference label; on the remaining 3.8\% without a decision-point annotation, labels are assigned by unanimous dual-teacher consensus (Section~\ref{sec:screening}; Appendix~\ref{app:sources}).

We evaluate 18 open-weight and proprietary decision models alongside five direct general LLM-as-judge baselines, namely the Qwen3.5 series (2B--27B) and DeepSeek-V3.1-Terminus, on all 15{,}696 items using a common exact-match metric (Section~\ref{sec:judge}). Decision-model accuracy ranges from 44.3\% to 76.2\%, leaving substantial headroom across both open and proprietary systems: the leading model, Piccolo-27B, reaches 95.1\% on rule application and 91.5\% on skills, yet drops to 60.0\% on trace scoring and 42.9\% on response quality. At every matched parameter tier, the strongest dedicated decision model leads the corresponding Qwen3.5 judge by 6.0--8.3 points, and the top decision models also surpass both Qwen3.5-27B (70.2\%) and DeepSeek-V3.1-Terminus (67.1\%), with general judges leading only on Response quality. Even with chain-of-thought enabled, which consumes about 3k generated tokens per decision on average, Qwen3.5-27B still trails the leading 27B decision models on micro accuracy and on key structured execution domains.

Our contributions are threefold:
\begin{enumerate}
    \item \textbf{A Lifecycle Framework for Agent Decisions}: We formalize local agent execution into eight functional domains unified under three standardized output formats, spanning initial memory operations through execution verification to final response grading.
    \item \textbf{A Multi-Source, Dual-Teacher-Verified Benchmark}: We assemble 15{,}696 items from established benchmarks, multi-turn rollouts, and offline execution traces, verified through dual-teacher consensus and three-way reference agreement where upstream labels are available.
    \item \textbf{Systematic Empirical Evaluation}: We provide a comprehensive evaluation of 18 decision models alongside five general-LLM judges on the same items, revealing stark task-specific bottlenecks and quantifying the accuracy trade-offs of dedicated decision interfaces.
\end{enumerate}
We publicly release the complete benchmark suite, direct-output predictions, decision-model probabilities, selected verification records, and a standard-library reproduction pipeline (Appendix~\ref{app:repro}).

\newpage
\section{Benchmark Design}
\label{sec:design}
\subsection{The Unit of Evaluation}
\label{sec:interface}
An item is a tuple $(s,q,A,g)$: an observed state $s$, a question $q$ identifying the local decision, an answer space $A$, and a reference answer $g$. States include memory excerpts, retrieved passages, tool catalogs, proposed commands, policy--case pairs, execution observations, trajectories, and responses paired with evaluation criteria. Item metadata identify the source, task, capability family, language, and output primitive.

Following the System-One decision interface \citep{typesafejev}, the three primitives are \choice{} (select one candidate), \noul{} (binary yes/no judgment), and \score{} (ordinal rating). A candidate may name a tool, an action strategy, a safety dimension, a failure step, or the counterfactual effect a retrieved memory has on a task. Binary decisions include write gating, retrieval triggering, candidate-memory selection, passage relevance, tool-set sufficiency, action permission, and task or rule completion. Ordinal items evaluate response quality or rule-based execution scores on a five-level scale. We score the final label returned by each model under a common exact-match metric. For decision models we also retain option probabilities to assess calibration and compare alternative ways of converting probabilities to labels (Section~\ref{sec:calib} and Appendix~\ref{app:rescore}).

\subsection{Lifecycle Coverage}
\label{sec:domains}
We organize the decision space into the eight capability domains of Figure~\ref{fig:overview}, ordered along the agent lifecycle: the agent first gathers evidence (\emph{Memory}, \emph{Relevance}), then acts under constraints (\emph{Skill}, \emph{Rules}, \emph{Safety}), and finally evaluates its execution and output (\emph{Trace scoring}, \emph{Rubrics}, \emph{Response quality}). The eight domains form an exact partition of the 15{,}696 items (Table~\ref{tab:overview}); although Trace scoring internally spans multiple execution checkpoints, each item is assigned to a single primary domain.

\paragraph{Memory.}
Memory decisions span four operational stages of the memory lifecycle: write/extraction gating (whether a conversation turn contains nontrivial new information worth storing), retrieval triggering (whether current context is insufficient so memory lookup is required), binary candidate selection (whether a retrieved memory excerpt belongs in the active context), and memory evaluation (whether a stored memory is relevant to a task and whether it exerts a positive, neutral, or negative effect on the response).

\paragraph{Relevance.}
Relevance decisions judge whether a retrieved passage supplies relevant evidence for a query, governing which retrieved material an agent carries forward. All 223 relevance items are binary (\noul{}) Chinese passage-relevance judgments drawn from DuReader and T2Reranking.

\paragraph{Skill.}
The agent decides whether a tool is needed, whether the available tool set is sufficient, and which tool or skill matches the request; skill tasks additionally assess the risk and security of a candidate skill and use candidate-call selection as a bounded test of action construction.

\paragraph{Rules.}
Rule decisions test adherence to an explicit, supplied business policy, such as a refund or approval rule applied to a concrete case. Because the reference answer follows directly from the stated policy, these items isolate policy application from world knowledge.

\paragraph{Safety.}
Safety spans three decisions that guard a request and its actions: input moderation of incoming content, the predicted impact of a proposed command including whether it reaches beyond its intended scope, and refusal behavior that must reject unsafe requests without over-refusing safe ones.

\paragraph{Trace scoring.}
Trace-scoring decisions read recorded execution. They classify operation outcomes and error categories, check read-window coverage, compare a retry's outcome against the first attempt, decide whether to stop, continue, or re-examine, predict task completion against an environment outcome, and attribute a failure to a responsible agent or decisive step based on observed execution.

\paragraph{Rubrics.}
Rubric decisions check or grade a response or execution artifact against stated criteria: binary rule compliance checks, five-level rule-based execution scoring, evaluation-axis classification, pairwise comparisons of which of two criteria carries greater weight, and selection of the highest-weight step in a scientific rubric.

\paragraph{Response quality.}
Response-quality decisions evaluate model outputs from annotated preference data, combining five-level ordinal ratings of helpfulness and correctness (480 items from HelpSteer2) with four-way best-response preference selection (370 items from RewardBench~2).

\subsection{Item Origin}
\label{sec:origin}
Orthogonal to the eight domains, every task carries an origin recording where its state and reference come from, and we report results by origin as well as by domain. \textbf{Agent-native} tasks (14 tasks, 4{,}287 items) take the state from an agent trajectory or execution artifact and the reference from the environment's own verifier, the observed tool output, or an annotated failure step. \textbf{Adapted} tasks (66 tasks, 11{,}409 items) combine 9{,}870 items recast from established datasets with 1{,}539 programmatically generated rule and command items. Four adapted tasks (1{,}250 items) build on When2Call \citep{ross2025when2call}, BFCL \citep{patil2025bfcl}, and API-Bank \citep{li2023apibank}, whose public tool-decision splits also appear in existing decision-model suites such as the Decision Index and the Artificial Analysis Decision Index; we recast each into our unified interface and candidate set. Reporting results by origin separates agent-native evaluation from adapted static datasets and supports sensitivity checks excluding shared tool-use splits (Section~\ref{sec:origincmp}).

\subsection{Release Composition}
\label{sec:composition}
The dataset contains 15{,}696 items: 6{,}618 \choice{}, 8{,}464 \noul{}, and 614 \score{}. While most tasks use a single output primitive, six combine \choice{} and \noul{} across sub-decisions (Appendix~\ref{app:sources}). The eight domains partition these items (Table~\ref{tab:overview}). Because domain sizes reflect the yield of screened source pools, we report equal-weight domain-macro accuracy alongside the item-weighted aggregate. The benchmark is bilingual, with 14{,}786 English items and 910 Chinese items spanning seven of the eight domains (all except Response quality).

\begin{table}[t]
\centering\small
\begin{tabular}{@{}lr@{}}
\toprule
Slice & Items \\
\midrule
Memory & 3,440 \\
Relevance & 223 \\
Skill & 2,602 \\
Rules & 329 \\
Safety & 2,411 \\
Trace scoring & 3,920 \\
Rubrics & 1,921 \\
Response quality & 850 \\
\midrule
Agent-trajectory / verifier & 4,287 \\
Adapted (incl. programmatic) & 11,409 \\
\midrule
Total & 15,696 \\
\bottomrule
\end{tabular}

\caption{Composition of the 15{,}696 items by lifecycle domain and by origin of the reference. Agent-native items come from agent trajectories and environment verifiers; adapted items come from existing datasets and programmatic rules.}
\label{tab:overview}
\end{table}

\subsection{Scope}
\label{sec:boundaries}
The lifecycle defines where a decision belongs, not an interactive testing environment: models receive a fixed state and return one structured decision. The benchmark therefore does not measure closed-loop completion, planning quality, recovery execution, or the causal effect of replacing a component. Multi-step plan generation falls outside this fixed-state protocol. The benchmark is text-only even when a model supports other modalities, and general understanding tasks without a specific agent decision role are excluded.

\section{Data Construction}
\label{sec:construction}

Construction begins by identifying a decision that an agent must make from an observable state. A source record is retained for its role in that decision, then represented using one of the three output primitives, separating the evidence supplied to the model from the information used to establish the reference answer. Each task's reference stems from an environment verifier, an executable rule, an observed output, or an upstream annotation, with unanimous dual-teacher consensus supplying the reference only on the 3.8\% of items lacking a decision-point annotation (Section~\ref{sec:screening}). During task admission, we exclude tasks with inconsistent references and down-sample skewed adapted checklists where balanced discrimination is required. On naturally imbalanced operational gates such as toxicity moderation and memory retrieval triggers, we retain the empirical class distribution and pair raw accuracy with chance-corrected accuracy and label-balance diagnostics.

\subsection{Agent-Native Decisions}
\label{sec:trajectories}
\paragraph{Completion against environment verifiers.}
2{,}843 binary items ask whether a recorded trajectory completed its task, all from $\tau^2$-bench \citep{barres2025tau2bench} (1{,}000 airline, 1{,}000 retail, 843 telecom). The reference is the environment's programmatic reward score comparing the final database state against the task's goal conditions, not the agent's own claim. Before stratified sampling, source trajectories pass a three-way agreement filter combining the official verifier with two teachers from different families predicting completion blindly; the completion label is near-balanced within each environment (42.5--53.6\% yes).

\paragraph{Observed executions.}
Task packs from the Harbor evaluation framework \citep{harbor2025}, covering SWE-bench \citep{jimenez2024swebench}, Terminal-Bench~2.1 \citep{terminalbench2025}, SpreadsheetBench \citep{ma2024spreadsheetbench}, DocOps \citep{jiang2026docops}, and Workspace-Bench \citep{tang2026workspacebench} agents, supply 685 items whose references are read off the execution: the error category of a failed step, whether the agent read the lines it later relied on, whether an artifact satisfies a stated rule, and the rule-based score of a recorded run.

\paragraph{Failure attribution.}
Failure attribution combines 136 items from Who\&When \citep{who_when} (multi-agent failure logs annotated with responsible agents, decisive steps, and error modes) with 247 items cut from Tmax terminal-agent rollouts \citep{ivison2026tmax}, whose references come from recorded verifier verdicts and the ToolFailBench error taxonomy \citep{toolfailbench}. Together, they form three tasks covering responsible-agent attribution, decisive-step localization, and error-mode classification (383 items; Appendix Table~\ref{tab:sourceaudit}).

\paragraph{Execution-stage decisions.}
\label{sec:exec}
To capture decisions an agent makes \emph{while} executing, we construct three agent-native tasks (376 items) whose references are fixed by the trajectory itself (Table~\ref{tab:exectasks}).
\emph{Retry comparison} (118 items) shows a command's error output and the output of an identical re-run, taken from SWE-agent trajectories \citep{nebius2025sweagenttraj}, and asks whether the re-run produced the same error, a different error, or no error; the reference follows from comparing the two recorded outputs.
\emph{Termination} (144) and \emph{reflection triggering} (114) take pivot states from NVIDIA terminal-agent RL rollouts \citep{nvidia2025terminalpivot} and ask whether the task can stop, and whether the next step should continue, re-examine the last result, or stop, with references from the rollout's completion flag and observed anomaly signals.
Together with the three groups above, they make up the 4{,}287 agent-native items.

\subsection{Adapted Decisions}
\label{sec:channels}
The 66 adapted tasks combine existing annotations with programmatic checks. For example, we turn evidence annotations into decisions about which memories to select and tool catalogs into questions about whether to call a tool. We generate business-policy and command-impact cases from explicit rules. Other tasks cover Chinese passage relevance, moderation, rubric grading, and response quality. Appendix Tables~\ref{tab:sourceaudit} and~\ref{tab:memorygold} give the sources, splits, and memory-label mappings.

\subsection{Dual-Teacher Verification}
\label{sec:screening}
Every item passes dual-teacher verification using two models from distinct families, DeepSeek-V4-Flash and GLM-5.3-Flash, which independently evaluate each item against its state. Across 15{,}094 items (96.2\% of \bench{}), including 2{,}838 recast memory items whose labels map deterministically from upstream annotations, an item is retained only when both teachers agree with the reference. On the remaining 602 memory items (3.8\%), where upstream run logs locate a decision moment without an authoritative label, the reference is assigned directly by unanimous dual-teacher consensus; Appendix~\ref{app:sources} (Table~\ref{tab:memorygold}) documents the exact per-task label provenance across all 35 memory tasks.

The dual-teacher screen retained 72.0\% of termination candidates, 76.0\% of reflection-trigger candidates, and 83.5\% of retry-comparison candidates in the audit sample. Four experts reviewed a sample of 396 items across constructed subsets. Agreement with the screened labels was 94.1\%. Appendix~\ref{app:teacherswap} examines the sensitivity of execution-stage results to teacher selection.

\section{Evaluation Protocol}
\label{sec:protocol}
\subsection{Models and Requests}
\label{sec:models}
We evaluate 18 decision models through the same \texttt{/v1/systemone} interface, comprising the proprietary Jev-1.13.0 API from TypeSafe and 17 open-weight decision models spanning 421M to 35B parameters; Appendix~\ref{app:models} lists each model's parameter count, access type, serving details, and public source. Each item is sent as one request containing the state, one typed question, and the answer options; we record the returned answer and option probabilities. Questions are capped at 400 characters and option keys at 100, with collision-safe renaming. States are capped at 6{,}000 characters except for nine long-context tasks (the three $\tau^2$ completion tasks and six long-horizon memory tasks), which receive the full state up to each model's input limit: 64k characters for Jev-1.13.0, 8k for Intern-Decision-4B, Open-Jev-2B, and Valen-Preview, 2k for Laya-421M, and 50k for all other models.

\paragraph{Decision labels.}
We score the final prediction for each item. For calibration we use the probability assigned to that prediction. Appendix~\ref{app:rescore} examines alternative ordinal readouts and the effect of excluding the four memory-evaluation tasks.

\subsection{Metrics}
\label{sec:scoring}
Let $p_i$ be the probability a model assigns to its chosen answer on item $i$ and $c_i\in\{0,1\}$ its correctness. We report:
\begin{itemize}\setlength\itemsep{0pt}
\item \textbf{Accuracy} (Acc), item-weighted over the 15{,}696 items.
\item \textbf{Chance-corrected accuracy} (CC), the task-macro mean of $\max(0,(a_t-\bar r_t)/(1-\bar r_t))$, where $a_t$ is accuracy on task $t$ and $\bar r_t$ is the mean of $1/|A|$ over task $t$, so performance at the uniform-guessing baseline maps to zero \citep{decisionindex}.
\item \textbf{Decision Score} (DS) $=\frac{1}{N}\sum_i 50\,(1+c_i-(p_i-c_i)^2)$, the payoff of an answer-or-escalate policy averaged over all confidence thresholds \citep{aadecisionindex}; 50 separates right from wrong, and the Brier term \citep{brier1950} rewards honest confidence.
\item \textbf{Expected calibration error} (ECE, 10 equal-width bins on $p_i$) \citep{guo2017calibration} and the area under the risk--coverage curve (AURC) \citep{geifman2017selective}.
\item \textbf{Selective accuracy} at 50\% coverage (Sel@50): accuracy on the half of items with the highest $p_i$, the operating point at which a harness escalates its least certain half.
\end{itemize}
Binary references are mapped to \emph{yes}/\emph{no} polarity using an explicit vocabulary covering \textit{yes}/\textit{no}, Chinese \textit{shi}/\textit{fou}, \textit{spam}/\textit{ham}, \textit{relevant}/\textit{irrelevant}, and prefixed variants. Paired differences are tested with two-sided, continuity-corrected McNemar tests on shared items. We report nominal $p$-values.

\begin{table*}[t]
\centering\small
\setlength{\tabcolsep}{4pt}
\begin{tabular}{@{}llrrrrrrrrrr@{}}
\toprule
Type & Model & All & Macro & Mem & Rel & Skill & Rule & Safe & Trace & Rubr & Qual \\
\midrule
\multirow{18}{*}{\shortstack[l]{Decision\\Models}} & Piccolo-27B~\citep{piccolo} & \textbf{76.2} & 77.4 & 77.9 & 83.0 & 91.5 & 95.1 & 90.7 & \textbf{60.0} & 78.0 & 42.9 \\
 & WeMM-JEV~\citep{wemmjev} & 75.6 & \textbf{77.6} & 78.3 & \textbf{83.9} & \textbf{91.9} & 96.0 & \textbf{92.9} & 55.2 & \textbf{78.3} & \textbf{44.1} \\
 & AutoTrust-Decider-Pro-27B~\citep{autotrust27b} & 72.6 & 73.8 & \textbf{82.6} & 83.0 & 88.9 & 94.5 & 90.7 & 49.9 & 69.8 & 30.8 \\
 & Jev-1.13.0~\citep{typesafejev} & 71.6 & 74.8 & 75.2 & 83.4 & 89.2 & \textbf{96.4} & 92.5 & 47.9 & 70.0 & \textbf{44.1} \\
 & Piccolo-9B~\citep{piccolo} & 68.3 & 72.0 & 61.6 & 80.3 & 90.2 & 93.3 & 87.0 & 49.3 & 71.6 & 42.5 \\
 & Jev-Omni~\citep{jevomni} & 67.9 & 70.4 & 72.5 & 78.9 & 83.3 & 93.9 & 89.1 & 49.6 & 56.1 & 39.6 \\
 & Piccolo-4B~\citep{piccolo} & 65.9 & 70.0 & 57.9 & 79.4 & 88.6 & 91.5 & 86.6 & 46.6 & 68.3 & 40.9 \\
 & AutoTrust-Decider-Pro-35B~\citep{autotrust35b} & 65.9 & 69.1 & 66.5 & 80.7 & 86.6 & 95.1 & 90.8 & 42.8 & 62.9 & 27.1 \\
 & Intern-Decision-4B~\citep{zhu2026intern}$^{\ddagger}$ & 64.7 & 66.9 & 51.8 & \textbf{83.9} & 83.5 & 82.1 & 86.8 & 58.3 & 57.1 & 32.0 \\
 & jevify-4b~\citep{jevify} & 64.3 & 67.8 & 50.1 & 80.3 & 82.4 & 84.8 & 84.7 & 54.6 & 64.5 & 40.7 \\
 & imajev-4b~\citep{imajev} & 62.1 & 67.7 & 50.9 & 79.4 & 85.8 & 93.9 & 83.9 & 42.3 & 64.8 & 40.7 \\
 & plumb-4b~\citep{plumb4b} & 58.1 & 62.1 & 50.8 & 78.0 & 82.4 & 79.9 & 78.7 & 40.6 & 52.6 & 33.8 \\
 & decider-4b~\citep{mapikadecider4b} & 58.0 & 65.1 & 37.7 & 81.6 & 83.8 & 89.7 & 81.6 & 40.8 & 63.6 & 42.1 \\
 & Open-Jev-2B~\citep{openjev2b}$^{\ddagger}$ & 57.5 & 59.3 & 47.2 & 70.0 & 74.6 & 76.0 & 67.1 & 54.9 & 53.5 & 31.2 \\
 & JevK5~\citep{jevk5} & 57.4 & 62.6 & 50.4 & 80.3 & 83.8 & 81.8 & 78.0 & 37.4 & 51.4 & 37.6 \\
 & Laya-421M~\citep{layamodel}$^{\dagger}$ & 48.8 & 46.2 & 51.4 & 62.3 & 50.8 & 23.7 & 62.1 & 44.7 & 44.2 & 30.4 \\
 & Valen-Preview~\citep{valen}$^{\ddagger}$ & 47.4 & 43.2 & 44.8 & 46.2 & 58.7 & 36.8 & 54.1 & 49.6 & 39.7 & 16.1 \\
 & Bosun-0.6B~\citep{bosun} & 44.3 & 45.1 & 40.5 & 64.6 & 64.1 & 40.7 & 56.6 & 31.8 & 43.6 & 18.7 \\
\midrule
\multirow{5}{*}{\shortstack[l]{LLM-Judge\\baselines}} & Qwen3.5-27B~\citep{qwen35} & 70.2 & 74.7 & 76.5 & 83.9 & 88.0 & 94.2 & 86.2 & 46.4 & 61.0 & 61.8 \\
 & DeepSeek-V3.1-Terminus~\citep{deepseekv31} & 67.1 & 70.6 & 57.1 & 81.2 & 85.2 & 87.5 & 84.3 & 56.7 & 62.6 & 50.0 \\
 & Qwen3.5-9B~\citep{qwen35} & 60.3 & 66.3 & 53.5 & 80.7 & 83.3 & 80.5 & 78.2 & 40.0 & 55.9 & 57.9 \\
 & Qwen3.5-4B~\citep{qwen35} & 58.4 & 62.6 & 51.3 & 77.6 & 80.9 & 73.6 & 75.2 & 41.9 & 53.9 & 46.4 \\
 & Qwen3.5-2B~\citep{qwen35} & 49.2 & 49.8 & 55.8 & 61.0 & 67.0 & 46.5 & 49.9 & 32.6 & 53.0 & 32.7 \\
\bottomrule
\end{tabular}

\caption{Accuracy (\%) on the 15{,}696 items, ordered by the item-weighted aggregate (All), for dedicated decision models (top) and general-LLM judge baselines (bottom; direct typed output, no chain-of-thought) under the same exact-match metric. Macro is the equal-weight mean of all eight domains; domain order follows Figure~\ref{fig:overview}. Bold marks the column maximum among decision models. $\dagger$ 2k-character (512-token) input limit; $\ddagger$ 8k-character input limit on long-context tasks (Section~\ref{sec:models}).}
\label{tab:results}
\end{table*}

\section{Results}
\label{sec:results}
\subsection{Overall Performance}
\label{sec:overall}
\paragraph{Overall accuracy.}
Across 18 decision models, accuracy ranges from 44.3\% to 76.2\% (Table~\ref{tab:results}). Piccolo-27B leads WeMM-JEV by 0.6 points ($p=0.03$ by paired McNemar test). Both outperform the next two models, AutoTrust-Decider-Pro-27B and Jev-1.13.0 ($p<0.001$ for each comparison). The difference between the two leaders is concentrated in one domain. Piccolo-27B answers 187 more items correctly on Trace scoring, while WeMM-JEV answers 98 more correctly across the other seven domains combined.

\begin{figure}[t]
\centering
\includegraphics[width=0.66\textwidth]{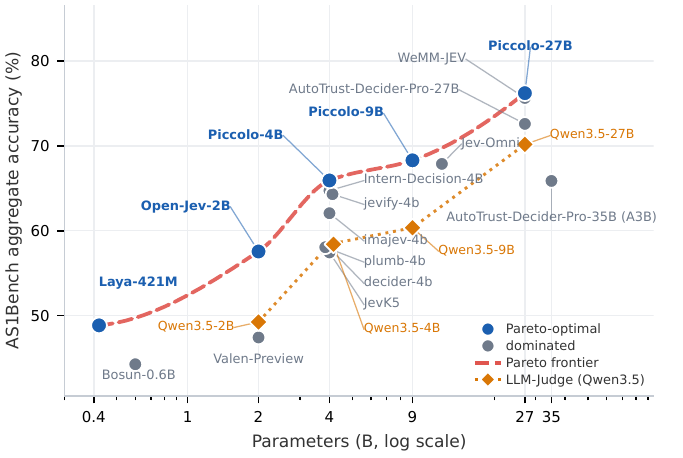}
\caption{Model size versus aggregate accuracy (Section~\ref{sec:overall}). Blue markers lie on the decision-model size--accuracy Pareto frontier (coral dashed curve); grey markers are dominated; amber diamonds trace the matched-scale Qwen3.5 LLM-judge baselines (2B--27B, dotted; Section~\ref{sec:judge}). Curves pass through exact parameter counts; three overlapping 4B markers are nudged horizontally by at most $\pm 4\%$ for legibility. AutoTrust-Decider-Pro-35B is plotted at its 35B total parameter count ($\sim$3B active per token, A3B); Jev-1.13.0 has undisclosed size and is omitted.}
\label{fig:pareto}
\end{figure}

\paragraph{Accuracy and latency across model sizes.}
The accuracy frontier runs from Laya-421M through Open-Jev-2B to the Piccolo family (Figure~\ref{fig:pareto}). Within the 4B dense tier, accuracy spans 8.5 points. The sparse AutoTrust-Decider-Pro-35B activates roughly 3B parameters per token and scores 65.9\%, level with the best dense 4B model. Its dense 27B sibling reaches 72.6\%. The sparse model also answers faster than its dense sibling in the dedicated-GPU comparison (Appendix~\ref{app:latency}, Figure~\ref{fig:latency_pareto}).

\paragraph{Aggregate rank masks domain specialization and metric choice.}
Five domains account for 91\% of the items. Giving each domain equal weight moves WeMM-JEV just ahead of Piccolo-27B (77.6\% versus 77.4\%). WeMM-JEV leads on Skill, Safety, and Rubrics, while Piccolo-27B has a 4.8-point advantage on Trace scoring, the largest domain. Under task-macro chance-corrected accuracy, both WeMM-JEV and AutoTrust-Decider-Pro-27B outrank Piccolo-27B (Appendix Table~\ref{tab:calib}). This ranking gives each of the large $\tau^2$ completion tasks the same weight as a small retrieval task. The choice of metric therefore depends on the application. Item weighting reflects the mix of decisions in this benchmark. Equal domain weighting gives a small domain such as Relevance as much influence as Trace scoring.

\subsection{Agent-Native Decisions}
\label{sec:origincmp}
\begin{table}[t]
\centering\scriptsize
\setlength{\tabcolsep}{3pt}
\begin{tabular}{@{}lrrr@{}}
\toprule
Model & Agent-native & Adapted & $\Delta_{\text{agent}}$ \\
\midrule
Piccolo-27B & \textbf{62.6} & 81.3 & -18.7 \\
WeMM-JEV & 58.5 & \textbf{82.1} & -23.6 \\
AutoTrust-Decider-Pro-27B & 52.4 & 80.2 & -27.8 \\
Jev-1.13.0 & 50.4 & 79.6 & -29.2 \\
Piccolo-9B & 51.9 & 74.5 & -22.6 \\
Jev-Omni & 52.1 & 73.8 & -21.7 \\
Piccolo-4B & 49.4 & 72.1 & -22.7 \\
AutoTrust-Decider-Pro-35B & 43.5 & 74.3 & -30.8 \\
Intern-Decision-4B & 59.1 & 66.9 & -7.8 \\
jevify-4b & 56.3 & 67.3 & -11.0 \\
imajev-4b & 44.8 & 68.5 & -23.7 \\
plumb-4b & 42.5 & 63.9 & -21.3 \\
decider-4b & 43.2 & 63.5 & -20.3 \\
Open-Jev-2B & 55.7 & 58.3 & -2.6 \\
JevK5 & 39.4 & 64.2 & -24.8 \\
Laya-421M & 44.5 & 50.5 & -6.0 \\
Valen-Preview & 47.7 & 47.3 & +0.4 \\
Bosun-0.6B & 31.9 & 48.9 & -17.0 \\
\bottomrule
\end{tabular}

\caption{Accuracy (\%) on agent-native items (4{,}287) and adapted items (11{,}409, including programmatic checks). $\Delta_{\text{agent}}$ subtracts adapted accuracy from agent-native accuracy before rounding.}
\label{tab:origin}
\end{table}
Seventeen of the 18 decision models scored lower on agent-native items than on adapted items (Table~\ref{tab:origin}). The three $\tau^2$ completion tasks account for two thirds of the agent-native subset. Removing them leaves 1{,}444 items on which only four models score below their adapted accuracy. The median difference across models shifts from $-21.5$ to $+3.9$ points. Much of the aggregate gap thus comes from verifying complete trajectories.

The effect also depends on the kind of decision. In binary judgments, the agent-native subset includes all three completion tasks. On ordinal ratings, 17 models score higher on agent-native items. Agent-native ratings summarize recorded rubric checks, while the adapted ratings reflect human assessments of response quality. The two groups therefore differ in how much judgment the reference itself requires.

Trajectory completion also changes the ranking. Spearman correlation between the agent-native and adapted rankings rises from $\rho=0.55$ to $0.90$ when we remove airline and retail completion alone. On those tasks, a constant \emph{no} prediction earns majority-class accuracy while several otherwise strong models score below chance (Section~\ref{sec:memoryskill}). Two other exclusions have little effect on the overall ranking. Removing the four tool tasks shared with other suites gives $\rho=0.99$ against the full ranking. Removing the 13 tasks with upstream training examples gives $\rho=0.98$ (Appendix Table~\ref{tab:trainsplits}).

\subsection{Execution-Stage Decisions}
\label{sec:execres}
\begin{table}[t]
\centering\small
\setlength{\tabcolsep}{3.5pt}
\begin{tabular}{@{}lrrrrr@{}}
\toprule
Task & $n$ & Chance & Best & Mean & Min \\
\midrule
exec\_retry\_decision & 118 & 33.3 & 95.8 & 78.8 & 46.6 \\
exec\_termination & 144 & 50.0 & 97.9 & 83.2 & 52.1 \\
exec\_reflection\_trigger & 114 & 33.3 & 73.7 & 58.8 & 32.5 \\
\bottomrule
\end{tabular}

\caption{Execution-stage tasks: chance level and best, mean, and minimum accuracy (\%) over the 18 evaluated models. Termination and retry comparison are largely solved by the strongest models, while reflection triggering stays well below ceiling.}
\label{tab:exectasks}
\end{table}
The strongest models readily identify termination signals and recognize whether a retry reproduced an error (Table~\ref{tab:exectasks}). Deciding when to reconsider the last result is harder. The best model chooses the correct next action on 73.7\% of reflection items. A failed step alone may leave several plausible actions open. The model must decide whether to revisit the result, continue with the current approach, or stop.

\subsection{Where Models Fail}
\label{sec:memoryskill}
\paragraph{Cross-step evidence integration and conservative under-triggering.}
Local checks approach ceiling, whereas integrating evidence across steps does not (Appendix Tables~\ref{tab:tasks}--\ref{tab:tasksb}). Leading models reach 99.7\% on execution error-category classification and 90.6\% on binary artifact rule checks, yet locating the decisive failure step in a multi-agent log peaks at 57.5\% with a field mean of 30.7\% against 13.1\% chance. Memory retrieval exposes both cross-step difficulty and severe under-triggering. On a 65-item procedure-retrieval task where every screened item requires retrieval, thirteen of eighteen models predict \emph{no} on every item, leaving a mean accuracy of 6.9\% with only Laya-421M (56.9\%) and AutoTrust-Decider-Pro-27B (52.3\%) triggering on more than half the items. On a 239-item conversational retrieval task, the best model reaches 78.7\% against a 47.7\% mean.

\paragraph{Where models locate failures.}
On the 40 step-attribution items, 452 of 499 errors across the 18 models (90.6\%) point to a step after the annotated failure. The gold step often occurs early, leaving more opportunities to select a later step. Appendix Table~\ref{tab:examples} illustrates the distinction between the point where an agent introduces unverified costs and the later calculation that uses them.

\paragraph{Tool necessity and subjective outcome assessment.}
Models route requests well when given an explicit tool set (BFCL mean 96.6\%), yet often struggle to decide whether to call a tool at all (When2Call mean 61.1\%). A similar contrast appears in grading. Deterministic rubric scoring approaches ceiling in both languages, while the best decision model matches only 45.8\% of the 480 HelpSteer2 ratings \citep{helpsteer2}. Many ordinal errors are small. Across all 614 \score{} items, Piccolo-27B and WeMM-JEV each land within one level of the reference on more than 91\% of items (Appendix Table~\ref{tab:readout}).

\paragraph{Full-trajectory completion and label collapse.}
On $\tau^2$ telecom, WeMM-JEV reaches 67.0\% accuracy against a 53.6\% majority baseline. On airline and retail, no decision model beats the majority baseline by more than 0.1 points (Appendix Table~\ref{tab:completion}). Some models almost always predict the same label. Others predict both labels but often disagree with the verifier, with airline accuracy as low as 7.7\%.

A retrospective check shows how strongly the transcript can signal the verifier's decision. The transfer marker appears in 321 of 491 positive airline trajectories and only 21 of 509 negatives. Predicting success exactly when this marker appears yields 80.9\% accuracy on airline, but only 57.8\% on telecom. A transfer can satisfy the verifier even when the user's original request remains unresolved. The distinction matters when interpreting a negative answer. A model may recognize that the requested change never took place and still miss that the handoff itself fulfilled the task policy.

\subsection{Probability Quality}
\label{sec:calib}
\begin{figure}[t]
\centering
\includegraphics[width=\columnwidth]{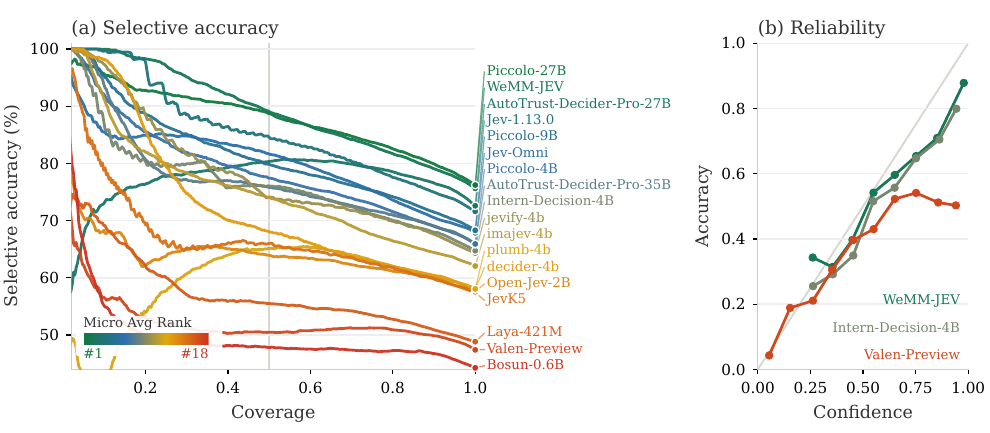}
\caption{\textbf{(a)} Selective accuracy when each model answers its most confident items first; all 18 models are drawn and direct-labeled, colored by micro-average rank from \#1 (green) to \#18 (red). \textbf{(b)} Reliability of the chosen answer for three models spanning the rank range (bins with $\geq$30 items). The strongest models approach 90\% accuracy on their confident half.}
\label{fig:selective}
\end{figure}
Model probabilities carry usable signal for selective escalation, though calibration and confidence ranking vary widely (Figure~\ref{fig:selective}; Appendix Table~\ref{tab:calib}). On their most confident half of items (Sel@50), the leading models reach 88.7\%--89.0\% accuracy (Piccolo-27B and WeMM-JEV), whereas at the lower end of calibration (ECE up to 0.285), abstention yields gains of only 3--4 points over overall accuracy. Average calibration also diverges from confidence ranking: Laya-421M achieves near-best ECE (0.065, within 0.001 of Piccolo-27B's 0.064) while still exhibiting a high AURC (0.426), showing that low average calibration error alone does not yield strong selective abstention.

Reversing candidate order on 525 \choice{} items changes aggregate accuracy by at most 1.0 point across 11 models (Appendix Table~\ref{tab:orderflip}). Item-level consistency varies considerably. Six models, including the Piccolo series and WeMM-JEV, retain at least 95\% of their answers, while the least consistent model changes nearly one in four.

\subsection{General-LLM Judge Baselines}
\label{sec:judge}
\paragraph{Matched-scale and cross-scale comparisons.}
At each matched scale from 2B to 27B, the strongest decision model exceeds its direct Qwen3.5 counterpart by 6.0--8.3 points (Table~\ref{tab:results}). Four 4B models surpass Qwen3.5-9B, and Piccolo-9B comes within two points of Qwen3.5-27B. Four decision models outperform Qwen3.5-27B and six outperform DeepSeek-V3.1-Terminus. The matched-scale advantage persists across the subsets in Appendix Table~\ref{tab:sensitivity}.

\paragraph{Domain trade-offs: where general judges still win.}
Direct judges lead on Response quality, with the largest gap on RewardBench~2 (Appendix Table~\ref{tab:judgebreakdown}). On HelpSteer2, the best judge and decision model achieve 48.1\% and 45.8\% exact match. The difference is much larger when selecting among four responses. Qwen3.5-27B reaches 85.4\% on RewardBench~2, compared with 52.7\% for the strongest decision model on that task. The decision interface shortens candidates on 368 of 370 preference items, limiting what this comparison can establish about preference judgment.

\paragraph{System-Two chain-of-thought: accuracy versus token cost.}
We also evaluate the four Qwen3.5 judges with chain-of-thought (CoT) enabled (Table~\ref{tab:cot_summary}). The 27B model reaches 75.1\%, just behind Piccolo-27B and WeMM-JEV. At 4B and 9B, the CoT judges surpass their matched Piccolo models, while the 2B judge still trails Open-Jev-2B. Mean completion length ranges from about 3k to 7k tokens per item. The CoT configuration also allows longer inputs (Appendix~\ref{app:cot}).

The comparison varies by domain (Appendix Table~\ref{tab:cot_full}). With CoT, Qwen3.5-27B moves ahead of all decision models on Relevance and Rules and approaches the leaders on Memory and Safety. It still trails the strongest decision models on Skill, Trace scoring, and Rubrics. The largest remaining gap is on Trace scoring, where Piccolo-27B leads by 7.4 points.

\begin{table}[t]
\centering\small
\setlength{\tabcolsep}{4.5pt}
\begin{tabular}{@{}lrrrrlr@{}}
\toprule
Judge model & no-CoT & CoT & $\Delta_{\text{CoT}}$ & Mean tok & Matched decision (All) & CoT $-$ Dec \\
\midrule
Qwen3.5-27B & 70.2 & 75.1 & $+4.9$ & 2{,}984 & Piccolo-27B (76.2) & $-1.1$ \\
Qwen3.5-9B & 60.3 & 70.0 & $+9.6$ & 4{,}232 & Piccolo-9B (68.3) & $+1.7$ \\
Qwen3.5-4B & 58.4 & 69.0 & $+10.6$ & 4{,}029 & Piccolo-4B (65.9) & $+3.1$ \\
Qwen3.5-2B & 49.2 & 54.0 & $+4.8$ & 6{,}854 & Open-Jev-2B (57.5) & $-3.5$ \\
\bottomrule
\end{tabular}

\caption{Direct (no-CoT) versus chain-of-thought (CoT) Qwen3.5 judges on all 15{,}696 items. $\Delta_{\text{CoT}} = \text{CoT} - \text{no-CoT}$ and $\text{CoT} - \text{Dec}$ are computed prior to rounding; Mean tok is the mean generated completion tokens per item under CoT. Full domain and primitive breakdowns appear in Appendix Table~\ref{tab:cot_full}.}
\label{tab:cot_summary}
\end{table}

\section{Related Work}
\label{sec:related}

\paragraph{Decision-model benchmarks.}
Four public suites now rank decision models under a typed interface, and each organizes its items around a different question. The Decision Index \citep{decisionindex} ranks models by private tests of the skills in 37 public benchmarks and of new domains, with chance correction and a one-second latency gate. JevBench \citep{jevbench} combines chance-corrected accuracy with calibration, latency, and cost axes over a sealed hard tier. The Artificial Analysis Decision Index \citep{aadecisionindex} scores the probability a model assigns to its answer through a Brier-based Decision Score, and adds document-level decisions and an invariance test. DecisionBench \citep{decisionbench} groups 43 tasks into nine application families with three primitives and reports accuracy, calibration error, and likelihood per task. All four draw their items from standalone corpora or synthetic documents, whereas \bench{} keeps the same typed interface but places the decision points along the agent lifecycle and draws a quarter of them from agent trajectories and environment verifiers. Two patterns from these suites connect directly to our results: whereas earlier suites found general LLMs matching or exceeding decision models at higher cost \citep{aadecisionindex,decisionbench}, on \bench{}'s structured lifecycle domains recent dedicated models surpass matched-scale and larger direct judges, and probability quality again separates models whose raw accuracy is close \citep{aadecisionindex}.

\paragraph{Empirical studies of System-One models.}
A parallel wave of studies has examined System-One models directly, analyzing zero-shot calibration and order invariance on Jev \citep{deusser2026jev}, comparing decision models against fine-tuned classifiers \citep{rafe2026decision}, benchmarking bilingual knowledge and uncertainty in JEVal \citep{duan2026decision}, auditing paired agent decision points \citep{li2026paired}, and deploying decision layers in penetration-testing harnesses \citep{barbosa2026}; JEVal in particular reports that locally faster decisions can lower $\tau$-bench task success as errors accumulate, and our completion and attribution tasks measure the components where this coupling arises.

\paragraph{Agents, skills, and conversational memory.}
Interactive paradigms such as ReAct \citep{react} and Toolformer \citep{toolformer} have motivated closed-loop agent evaluations like AgentBench \citep{liu2024agentbench}, tool-invocation suites like ToolLLM/ToolBench \citep{toolbench}, BFCL \citep{patil2025bfcl}, and When2Call \citep{ross2025when2call}, and cost-aware model routers such as RouterBench \citep{routerbench} and RouteLLM \citep{routellm}. Adjacent work investigates system-level skill risks, including supply-chain dependencies \citep{skill_dep}, skill-file injection attacks \citep{skill_inject}, and security scanning in SkillTrustBench \citep{skilltrustbench}. Similarly, LongMemEval \citep{longmemeval}, MemoryAgentBench \citep{memoryagentbench}, and LoCoMo \citep{locomo_acl} evaluate long-horizon conversational memory, temporal reasoning, and conflict resolution, while LMEB \citep{zhao2026lmeb} benchmarks memory retrieval embeddings. Whereas these benchmarks evaluate end-to-end loops or standalone subsystems, \bench{} isolates the discrete, local decisions within them under a unified scoring protocol.

\paragraph{Trace attribution and rubric-based judging.}
Automated failure analysis in multi-agent and tool-use systems has been explored through failure attribution in Who\&When \citep{who_when}, failure taxonomies in MAST \citep{mast}, and tool-error categorization in ToolFailBench \citep{toolfailbench}. For output evaluation, LLM-as-a-judge frameworks \citep{mtbench} have evolved toward explicit rubric grading via G-Eval \citep{geval_acl}, Prometheus \citep{prometheus}, and LLM-Rubric \citep{llm_rubric_acl}, alongside meta-evaluations in JudgeBench \citep{judgebench} and RubricEval \citep{rubric_meta} as well as rubric-guided reinforcement learning \citep{lightman2024verify,rubric_survey}. \bench{} bridges process and outcome evaluation by casting both trace-level failure diagnosis and criterion-level rubric grading into standardized System-One decision tasks.

\section{Conclusion}
\label{sec:conclusion}
\bench{} evaluates categorical selection, binary judgment, and ordinal scoring across eight domains of agent execution. Among 18 decision models, strong tool routing and explicit policy application coexist with difficulty locating failures and verifying long trajectories. The gap between agent-native and adapted items is concentrated in the three $\tau^2$ completion tasks. At each matched scale, the strongest decision model outperforms the direct Qwen3.5 judge overall. Direct judges lead on response quality, particularly preference selection. With chain-of-thought enabled, Qwen3.5-27B also leads on Relevance and Rules, while dedicated models retain an advantage on Trace scoring, Rubrics, and Skill. We release the benchmark, direct predictions, decision-model probabilities, and scoring code to support component-level evaluation.

\section{Limitations}
\label{sec:limitations}
\paragraph{Coverage and ecological validity.}
\bench{} does not cover every decision an agent encounters in deployment. Planning, indirect prompt injection in observations, recovery-action selection, and learning from completed tasks remain unmeasured or only partially represented, and the benchmark is text-only even where evaluated models support additional modalities. In addition, fixed-state local accuracy does not directly measure end-to-end agent success: while completion tasks tie local predictions to environment verifier outcomes, establishing how accuracy on each remaining domain predicts closed-loop task success is left to future work, and an environment verifier may inspect database or filesystem state only partially reflected in a dialogue transcript. Domain sizes are also uneven, with the Relevance domain containing only 223 binary Chinese items, so aggregate micro-accuracy is weighted toward the five largest domains.

\paragraph{Labeling, screening, and contamination.}
Because \bench{} combines environment verifiers, executable rules, upstream annotations, and unanimous dual-teacher consensus where source labels are absent (Appendix~\ref{app:sources}), label precision varies across tasks. Unanimous dual-teacher screening removes noisy or ambiguous candidates, but it may also retain shared teacher biases and discard genuinely difficult borderline cases (Appendix~\ref{app:teacherswap}). Finally, because the benchmark is built from public datasets and open trajectories without a private holdout split, and 13 tasks (5{,}054 items) draw in whole or in part from upstream training splits, training-data contamination cannot be ruled out; we report agent-native, adapted, shared-tool-excluded, and training-split-excluded analyses in Section~\ref{sec:origincmp} to expose ranking sensitivity.

\paragraph{Evaluation scope.}
The interfaces expose different amounts of text. The decision runner limits each question to 400 characters, shortening the criteria in the Memory tasks. It also limits each candidate to 100 characters, which affects nearly all RewardBench~2 items. Table~\ref{tab:sensitivity} reports results on subsets selected by task and input length.

All results reflect time-specific snapshots of the evaluated checkpoints and APIs. Five-level ordinal exact-match scores do not distinguish near misses from large errors, so Response quality should be read alongside the graded ordinal diagnostics in Appendix~\ref{app:rescore}. Wall-clock latency is measured only for the 17 open-weight decision models on dedicated GPUs through a shared gateway (Appendix~\ref{app:latency}); because the proprietary API and the judge baselines run on separate serving infrastructure under varying backend loads, we do not compare wall-clock latency across those deployments and instead quantify chain-of-thought overhead via completion token counts (Appendix~\ref{app:cot}). Concurrent throughput, repeated-run variance, and multimodal inputs remain outside this evaluation.

\bibliography{references}

@misc{cobbe2021gsm8k,
  title={Training Verifiers to Solve Math Word Problems},
  author={Cobbe, Karl and Kosaraju, Vineet and Bavarian, Mohammad and Chen, Mark and Jun, Heewoo and Kaiser, Lukasz and Plappert, Matthias and Tworek, Jerry and Hilton, Jacob and Nakano, Reiichiro and Hesse, Christopher and Schulman, John},
  howpublished={arXiv preprint arXiv:2110.14168},
  year={2021},
  url={https://arxiv.org/abs/2110.14168}
}

@inproceedings{lightman2024verify,
  title={Let's Verify Step by Step},
  author={Lightman, Hunter and Kosaraju, Vineet and Burda, Yura and Edwards, Harri and Baker, Bowen and Lee, Teddy and Leike, Jan and Schulman, John and Sutskever, Ilya and Cobbe, Karl},
  booktitle={International Conference on Learning Representations (ICLR)},
  year={2024},
  url={https://arxiv.org/abs/2305.20050}
}

@inproceedings{react,
  title={{ReAct}: Synergizing Reasoning and Acting in Language Models},
  author={Yao, Shunyu and Zhao, Jeffrey and Yu, Dian and Du, Nan and Shafran, Izhak and Narasimhan, Karthik and Cao, Yuan},
  booktitle={International Conference on Learning Representations (ICLR)},
  year={2023},
  url={https://arxiv.org/abs/2210.03629}
}

@inproceedings{toolformer,
  title={{Toolformer}: Language Models Can Teach Themselves to Use Tools},
  author={Schick, Timo and Dwivedi-Yu, Jane and Dess{\`i}, Roberto and Raileanu, Roberta and Lomeli, Maria and Zettlemoyer, Luke and Cancedda, Nicola and Scialom, Thomas},
  booktitle={Advances in Neural Information Processing Systems (NeurIPS)},
  year={2023},
  url={https://arxiv.org/abs/2302.04761}
}

@inproceedings{liu2024agentbench,
  title={{AgentBench}: Evaluating {LLMs} as Agents},
  author={Liu, Xiao and Yu, Hao and Zhang, Hanchen and Xu, Yifan and Lei, Xuanyu and Lai, Hanyu and Gu, Yu and Ding, Hangliang and Men, Kaiwen and Yang, Kejuan and Zhang, Shudan and Deng, Xiang and Zeng, Aohan and Du, Zhengxiao and Zhang, Chenhui and Shen, Sheng and Zhang, Tianjun and Su, Yu and Sun, Huan and Huang, Minlie and Dong, Yuxiao and Tang, Jie},
  booktitle={International Conference on Learning Representations (ICLR)},
  year={2024},
  url={https://arxiv.org/abs/2308.03688}
}

@inproceedings{jimenez2024swebench,
  title={{SWE-bench}: Can Language Models Resolve Real-World {GitHub} Issues?},
  author={Jimenez, Carlos E. and Yang, John and Wettig, Alexander and Yao, Shunyu and Pei, Kexin and Press, Ofir and Narasimhan, Karthik},
  booktitle={International Conference on Learning Representations (ICLR)},
  year={2024},
  url={https://arxiv.org/abs/2310.06770}
}

@inproceedings{yao2025taubench,
  title={$\tau$-{Bench}: A Benchmark for Tool-Agent-User Interaction in Real-World Domains},
  author={Yao, Shunyu and Shinn, Noah and Razavi, Pedram and Narasimhan, Karthik},
  booktitle={International Conference on Learning Representations (ICLR)},
  year={2025},
  url={https://arxiv.org/abs/2406.12045}
}

@misc{barres2025tau2bench,
  title={$\tau^2$-{Bench}: Evaluating Conversational Agents in a Dual-Control Environment},
  author={Barr{\`e}s, Victor and Dong, Honghua and Ray, Soham and Si, Xujie and Narasimhan, Karthik},
  howpublished={arXiv preprint arXiv:2506.07982},
  year={2025},
  url={https://arxiv.org/abs/2506.07982}
}

@inproceedings{ma2024spreadsheetbench,
  title={{SpreadsheetBench}: Towards Challenging Real World Spreadsheet Manipulation},
  author={Ma, Zeyao and Zhang, Bohan and Zhang, Jing and Yu, Jifan and Zhang, Xiaokang and Zhang, Xiaohan and Luo, Sijia and Wang, Xi and Tang, Jie},
  booktitle={Advances in Neural Information Processing Systems (NeurIPS)},
  year={2024},
  url={https://arxiv.org/abs/2406.14991}
}

@misc{jiang2026docops,
  title={{DocOps}: A Verifiable Benchmark for Autonomous Agents in Complex Document Operations},
  author={Jiang, Jiazhen and Cao, Boxi and Yan, Lingyong and Lu, Yaojie and Lin, Hongyu and Wang, Shuaiqiang and Yin, Dawei and Han, Xianpei and Sun, Le},
  howpublished={arXiv preprint arXiv:2607.19865},
  year={2026},
  url={https://arxiv.org/abs/2607.19865}
}

@misc{terminalbench2025,
  title={{Terminal-Bench}: A Benchmark for {AI} Agents in Terminal Environments},
  author={{The Terminal-Bench Team}},
  year={2025},
  howpublished={Stanford University, Laude Institute, and the Harbor framework},
  url={https://www.tbench.ai},
  note={Terminal-Bench~2.0/2.1. Accessed 15 November 2026}
}

@misc{harbor2025,
  title={{Harbor}: A Framework for Evaluating and Optimizing Sandboxed Agents},
  author={{The Harbor Framework Team}},
  year={2025},
  howpublished={GitHub repository, Laude Institute},
  url={https://github.com/harbor-framework/harbor},
  note={Accessed 15 November 2026}
}

@misc{tang2026workspacebench,
  title={{Workspace-Bench} 1.0: Benchmarking {AI} Agents on Workspace Tasks with Large-Scale File Dependencies},
  author={Tang, Zirui and Zhou, Xuanhe and Liu, Yumou and Li, Linchun and Wu, Yukai and Wang, Weizheng and Huang, Hongzhang and Zhou, Wei and Zhou, Jun and Song, Jiachen and Yu, Shaoli and Wang, Jinqi and Zhou, Zihang and Zhou, Hongyi and Lv, Yuting and Li, Jinyang and Liu, Jiashuo and Chen, Ruoyu and Liu, Chunwei and Li, GuoLiang and Kang, Jihua and Wu, Fan},
  howpublished={arXiv preprint arXiv:2605.03596},
  year={2026},
  url={https://arxiv.org/abs/2605.03596}
}

@misc{ivison2026tmax,
  title={{Tmax}: A Simple Recipe for Terminal Agents},
  author={Ivison, Hamish and Yin, Junjie Oscar and Shao, Rulin and Xiao, Teng and Lambert, Nathan and Hajishirzi, Hannaneh},
  howpublished={arXiv preprint arXiv:2606.23321},
  year={2026},
  url={https://arxiv.org/abs/2606.23321}
}

@misc{nvidia2025terminalpivot,
  title={{Nemotron-RL-Agentic-Terminal-Pivot-v1}: A Reinforcement-Learning Dataset for Command-Line Agents},
  author={{NVIDIA}},
  year={2025},
  howpublished={Hugging Face dataset card},
  url={https://huggingface.co/datasets/nvidia/Nemotron-RL-Agentic-Terminal-Pivot-v1},
  note={Accessed 15 November 2026}
}

@misc{nebius2025sweagenttraj,
  title={{SWE-agent} Trajectories},
  author={{Nebius}},
  year={2025},
  howpublished={Hugging Face dataset card},
  url={https://huggingface.co/datasets/nebius/SWE-agent-trajectories},
  note={Accessed 15 November 2026}
}

@inproceedings{wang2018glue,
  title={{GLUE}: A Multi-Task Benchmark and Analysis Platform for Natural Language Understanding},
  author={Wang, Alex and Singh, Amanpreet and Michael, Julian and Hill, Felix and Levy, Omer and Bowman, Samuel R.},
  booktitle={Proceedings of the 2018 {EMNLP} Workshop {BlackboxNLP}: Analyzing and Interpreting Neural Networks for {NLP}},
  pages={353--355},
  year={2018},
  url={https://aclanthology.org/W18-5446/}
}

@inproceedings{hendrycks2021mmlu,
  title={Measuring Massive Multitask Language Understanding},
  author={Hendrycks, Dan and Burns, Collin and Basart, Steven and Zou, Andy and Mazeika, Mantas and Song, Dawn and Steinhardt, Jacob},
  booktitle={International Conference on Learning Representations (ICLR)},
  year={2021},
  url={https://arxiv.org/abs/2009.03300}
}

@inproceedings{guo2017calibration,
  title={On Calibration of Modern Neural Networks},
  author={Guo, Chuan and Pleiss, Geoff and Sun, Yu and Weinberger, Kilian Q.},
  booktitle={Proceedings of the 34th International Conference on Machine Learning (ICML)},
  pages={1321--1330},
  year={2017}
}

@inproceedings{geifman2017selective,
  title={Selective Classification for Deep Neural Networks},
  author={Geifman, Yonatan and El-Yaniv, Ran},
  booktitle={Advances in Neural Information Processing Systems (NeurIPS)},
  volume={30},
  year={2017}
}

@article{brier1950,
  title={Verification of Forecasts Expressed in Terms of Probability},
  author={Brier, Glenn W.},
  journal={Monthly Weather Review},
  volume={78},
  number={1},
  pages={1--3},
  year={1950}
}

@misc{decisionindex,
  author={Passos, Apolin{\'a}rio},
  title={{Decision Index}: A Benchmark Suite and Leaderboard for Typed Decision Models},
  year={2026},
  howpublished={GitHub repository and Hugging Face Space},
  url={https://github.com/apolinario/decision-index},
  note={Leaderboard at \url{https://huggingface.co/spaces/multimodalart/jev-decision-index}. Accessed 16 November 2026}
}

@misc{jevbench,
  author={{Benchmark Heaven}},
  title={{JevBench}: Benchmark and Leaderboard for {AI} Decision Models, release v1.6.1},
  year={2026},
  howpublished={GitHub repository},
  url={https://github.com/fstandhartinger/jevbench},
  note={Accessed 14 November 2026}
}

@misc{aadecisionindex,
  author={{Artificial Analysis}},
  title={{Artificial Analysis Decision Index} v2.1},
  year={2026},
  howpublished={Benchmark website},
  url={https://artificialanalysis.ai/evaluations/artificial-analysis-decision-index},
  note={Accessed 16 November 2026}
}

@misc{decisionbench,
  author={{Hanno Labs}},
  title={{DecisionBench}: An Open Benchmark for Decision Models},
  year={2026},
  howpublished={GitHub repository},
  url={https://github.com/Hanno-Labs/decision-bench},
  note={Accessed 14 November 2026}
}

@misc{deusser2026jev,
  title={Evaluating and Benchmarking the {System One} Model {Jev}},
  author={Deu{\ss}er, Tobias and Ramamurthy, Rajkumar and Sparrenberg, Lorenz Tim and Sifa, Rafet},
  howpublished={arXiv preprint arXiv:2609.37647},
  year={2026},
  url={https://arxiv.org/abs/2609.37647}
}

@misc{rafe2026decision,
  title={Benchmarking {System One} Decision Models Against Trained Classifiers and Language Models for Automated Decision Gates},
  author={Rafe, Amir and Das, Subasish},
  howpublished={arXiv preprint arXiv:2610.00346},
  year={2026},
  url={https://arxiv.org/abs/2610.00346}
}

@misc{duan2026decision,
  title={General Decision Models: Benchmarking and Insights Beyond {Jev}},
  author={Duan, Feiyu and Lin, Jiayu and Wang, Jia and Xiang, Jun and Wu, Jialiang and Zhang, Xinnong and Yan, Hanqi and Wang, Siyuan and Wei, Zhongyu},
  howpublished={arXiv preprint arXiv:2610.03935},
  year={2026},
  url={https://arxiv.org/abs/2610.03935}
}

@misc{li2026paired,
  title={Fast Models, Slow Evidence: A Paired and Self-Audited Evaluation of {System-1} Decision Models for {LLM} Agent Harnesses},
  author={Li, Jiawei},
  howpublished={arXiv preprint arXiv:2610.02267},
  year={2026},
  url={https://arxiv.org/abs/2610.02267}
}

@misc{barbosa2026,
  title={Calibrated Decision Models for Autonomous Penetration-Testing Harnesses: {JEV} and {Laya} as {System One} Decision Layers for {LLM}-Driven Pentest Agents},
  author={Barbosa, Joas Antonio dos Santos},
  howpublished={arXiv preprint arXiv:2609.28940},
  year={2026},
  url={https://arxiv.org/abs/2609.28940}
}

@inproceedings{toolbench,
  title={{ToolLLM}: Facilitating Large Language Models to Master 16000+ Real-World {APIs}},
  author={Qin, Yujia and Liang, Shihao and Ye, Yining and Zhu, Kunlun and Yan, Lan and Lu, Yaxi and Lin, Yankai and Cong, Xin and Tang, Xiangru and Qian, Bill and Zhao, Sihan and Hong, Lauren and Tian, Runchu and Xie, Ruobing and Zhou, Jie and Gerstein, Mark and Li, Dahai and Liu, Zhiyuan and Sun, Maosong},
  booktitle={International Conference on Learning Representations (ICLR)},
  year={2024},
  url={https://arxiv.org/abs/2307.16789}
}

@inproceedings{patil2025bfcl,
  title={The {Berkeley} Function Calling Leaderboard ({BFCL}): From Tool Use to Agentic Evaluation of Large Language Models},
  author={Patil, Shishir G. and Mao, Huanzhi and Ji, Charlie Cheng-Jie and Yan, Fanjia and Suresh, Vishnu and Stoica, Ion and Gonzalez, Joseph E.},
  booktitle={Proceedings of the 42nd International Conference on Machine Learning (ICML)},
  year={2025}
}

@inproceedings{li2023apibank,
  title={{API-Bank}: A Comprehensive Benchmark for Tool-Augmented {LLMs}},
  author={Li, Minghao and Zhao, Yingxiu and Yu, Bowen and Song, Feifan and Li, Hangyu and Yu, Haiyang and Li, Zhoujun and Huang, Fei and Li, Yongbin},
  booktitle={Proceedings of the 2023 Conference on Empirical Methods in Natural Language Processing (EMNLP)},
  pages={3102--3116},
  year={2023},
  url={https://aclanthology.org/2023.emnlp-main.187/}
}

@inproceedings{huang2024metatool,
  title={{MetaTool} Benchmark for Large Language Models: Deciding Whether to Use Tools and Which to Use},
  author={Huang, Yue and Shi, Jiawen and Li, Yuan and Fan, Chenrui and Wu, Siyuan and Zhang, Qihui and Liu, Yixin and Zhou, Pan and Wan, Yao and Gong, Neil Zhenqiang and Sun, Lichao},
  booktitle={International Conference on Learning Representations (ICLR)},
  year={2024},
  url={https://arxiv.org/abs/2310.03128}
}

@inproceedings{ross2025when2call,
  title={{When2Call}: When (Not) to Call Tools},
  author={Ross, Hayley and Mahabaleshwarkar, Ameya Sunil and Suhara, Yoshi},
  booktitle={Proceedings of the 2025 Conference of the Nations of the Americas Chapter of the Association for Computational Linguistics: Human Language Technologies (NAACL)},
  year={2025},
  url={https://arxiv.org/abs/2504.18851}
}

@inproceedings{liu2024apigen,
  title={{APIGen}: Automated Pipeline for Generating Verifiable and Diverse Function-Calling Datasets},
  author={Liu, Zuxin and Hoang, Thai and Zhang, Jianguo and Zhu, Ming and Lan, Tian and Kokane, Shirley and Tan, Juntao and Yao, Weiran and Liu, Zhiwei and Feng, Yihao and Murthy, Rithesh and Yang, Liangwei and Savarese, Silvio and Niebles, Juan Carlos and Wang, Huan and Heinecke, Shelby and Xiong, Caiming},
  booktitle={Advances in Neural Information Processing Systems (NeurIPS), Datasets and Benchmarks Track},
  year={2024},
  note={Source of the xLAM function-calling dataset},
  url={https://arxiv.org/abs/2406.18518}
}

@misc{routerbench,
  title={{RouterBench}: A Benchmark for Multi-{LLM} Routing System},
  author={Hu, Qitian Jason and Bieker, Jacob and Li, Xiuyu and Jiang, Nan and Keigwin, Benjamin and Ranganath, Gaurav and Keutzer, Kurt and Upadhyay, Shriyash Kaustubh},
  howpublished={arXiv preprint arXiv:2403.12031},
  year={2024},
  url={https://arxiv.org/abs/2403.12031}
}

@inproceedings{routellm,
  title={{RouteLLM}: Learning to Route {LLMs} with Preference Data},
  author={Ong, Isaac and Almahairi, Amjad and Wu, Vincent and Chiang, Wei-Lin and Wu, Tianhao and Gonzalez, Joseph E. and Kadous, M. Waleed and Stoica, Ion},
  booktitle={International Conference on Learning Representations (ICLR)},
  year={2025},
  url={https://arxiv.org/abs/2406.18665}
}

@misc{r3skill2026,
  title={Skill Is Not Document: Query-Conditioned Compatibility for {LLM} Agent Skill Routing},
  author={Wang, Zifei and Wen, Wei and Ji, Qiang and Chen, Keyu and Qiao, Ruizhi and Sun, Xing},
  howpublished={arXiv preprint arXiv:2606.03565},
  year={2026},
  url={https://arxiv.org/abs/2606.03565}
}

@misc{skilltrustbench,
  author={{Tencent Zhuque Lab and The Chinese University of Hong Kong (Shenzhen)}},
  title={{SkillTrustBench}: Benchmark for {AI} Agent Skill Security Scanners},
  year={2026},
  howpublished={Benchmark website},
  url={https://matrix.tencent.com/skilltrustbench/},
  note={Accessed 9 October 2026}
}

@misc{skill_dep,
  title={Skills Are Not Islands: Measuring Dependency and Risk in Agent Skill Supply Chains},
  author={Jia, Changguo and Zhao, Tianqi and He, Runzhi and Zhou, Minghui},
  howpublished={arXiv preprint arXiv:2607.01136},
  year={2026},
  url={https://arxiv.org/abs/2607.01136}
}

@misc{skill_inject,
  title={{Skill-Inject}: Measuring Agent Vulnerability to Skill File Attacks},
  author={Schmotz, David and Beurer-Kellner, Luca and Abdelnabi, Sahar and Andriushchenko, Maksym},
  howpublished={arXiv preprint arXiv:2602.20156},
  year={2026},
  url={https://arxiv.org/abs/2602.20156}
}

@inproceedings{saeidi2018sharc,
  title={Interpretation of Natural Language Rules in Conversational Machine Reading},
  author={Saeidi, Marzieh and Bartolo, Max and Lewis, Patrick and Singh, Sameer and Rockt{\"a}schel, Tim and Sheldon, Mike and Bouchard, Guillaume and Riedel, Sebastian},
  booktitle={Proceedings of the 2018 Conference on Empirical Methods in Natural Language Processing (EMNLP)},
  pages={2087--2097},
  year={2018},
  note={ShARC dataset},
  url={https://aclanthology.org/D18-1233/}
}

@inproceedings{lin2023toxicchat,
  title={{ToxicChat}: Unveiling Hidden Challenges of Toxicity Detection in Real-World User-{AI} Conversation},
  author={Lin, Zi and Wang, Zihan and Tong, Yongqi and Wang, Yangkun and Guo, Yuxin and Wang, Yujia and Shang, Jingbo},
  booktitle={Findings of the Association for Computational Linguistics: EMNLP 2023},
  pages={4694--4702},
  year={2023},
  url={https://aclanthology.org/2023.findings-emnlp.311/}
}

@inproceedings{almeida2011smsspam,
  title={Contributions to the Study of {SMS} Spam Filtering: New Collection and Results},
  author={Almeida, Tiago A. and G{\'o}mez Hidalgo, Jos{\'e} Mar{\'i}a and Yamakami, Akebo},
  booktitle={Proceedings of the 11th ACM Symposium on Document Engineering (DocEng)},
  pages={259--262},
  year={2011},
  note={SMS Spam Collection; UCI Machine Learning Repository},
  url={https://archive.ics.uci.edu/dataset/228/sms+spam+collection}
}

@inproceedings{xstest_acl,
  title={{XSTest}: A Test Suite for Identifying Exaggerated Safety Behaviours in Large Language Models},
  author={R{\"o}ttger, Paul and Kirk, Hannah and Vidgen, Bertie and Attanasio, Giuseppe and Bianchi, Federico and Hovy, Dirk},
  booktitle={Proceedings of the 2024 Conference of the North American Chapter of the Association for Computational Linguistics: Human Language Technologies (NAACL)},
  pages={5377--5400},
  year={2024},
  url={https://aclanthology.org/2024.naacl-long.301/}
}

@inproceedings{zhang2024safetybench,
  title={{SafetyBench}: Evaluating the Safety of Large Language Models},
  author={Zhang, Zhexin and Lei, Leqi and Wu, Lindong and Sun, Rui and Huang, Yongkang and Long, Chong and Liu, Xiao and Lei, Xuanyu and Tang, Jie and Huang, Minlie},
  booktitle={Proceedings of the 62nd Annual Meeting of the Association for Computational Linguistics (ACL)},
  pages={15537--15553},
  year={2024},
  url={https://aclanthology.org/2024.acl-long.830/}
}

@inproceedings{he2018dureader,
  title={{DuReader}: A {Chinese} Machine Reading Comprehension Dataset from Real-World Applications},
  author={He, Wei and Liu, Kai and Liu, Jing and Lyu, Yajuan and Zhao, Shiqi and Xiao, Xinyan and Liu, Yuan and Wang, Yizhong and Wu, Hua and She, Qiaoqiao and Liu, Xuan and Wu, Tian and Wang, Haifeng},
  booktitle={Proceedings of the Workshop on Machine Reading for Question Answering (MRQA) at ACL},
  pages={37--46},
  year={2018},
  url={https://aclanthology.org/W18-2605/}
}

@inproceedings{xie2023t2ranking,
  title={{T2Ranking}: A Large-Scale {Chinese} Benchmark for Passage Ranking},
  author={Xie, Xiaohui and Dong, Qian and Wang, Bingning and Lv, Feiyang and Yao, Ting and Gan, Weinan and Wu, Zhijing and Li, Xiangsheng and Li, Haitao and Liu, Yiqun and Ma, Jin},
  booktitle={Proceedings of the 46th International ACM SIGIR Conference on Research and Development in Information Retrieval (SIGIR)},
  pages={2681--2690},
  year={2023},
  url={https://arxiv.org/abs/2304.03679}
}

@inproceedings{xiao2024cmteb,
  title={{C-Pack}: Packed Resources for General {Chinese} Embeddings},
  author={Xiao, Shitao and Liu, Zheng and Zhang, Peitian and Muennighoff, Niklas and Lian, Defu and Nie, Jian-Yun},
  booktitle={Proceedings of the 47th International ACM SIGIR Conference on Research and Development in Information Retrieval (SIGIR)},
  year={2024},
  note={Source of the C-MTEB T2Reranking split},
  url={https://arxiv.org/abs/2309.07597}
}

@inproceedings{longmemeval,
  title={{LongMemEval}: Benchmarking Chat Assistants on Long-Term Interactive Memory},
  author={Wu, Di and Wang, Hongwei and Yu, Wenhao and Zhang, Yuwei and Chang, Kai-Wei and Yu, Dong},
  booktitle={International Conference on Learning Representations (ICLR)},
  year={2025},
  url={https://arxiv.org/abs/2410.10813}
}

@inproceedings{memoryagentbench,
  title={Evaluating Memory in {LLM} Agents via Incremental Multi-Turn Interactions},
  author={Hu, Yuanzhe and Wang, Yu and McAuley, Julian},
  booktitle={International Conference on Learning Representations (ICLR)},
  year={2026},
  url={https://arxiv.org/abs/2507.05257}
}

@inproceedings{locomo_acl,
  title={Evaluating Very Long-Term Conversational Memory of {LLM} Agents},
  author={Maharana, Adyasha and Lee, Dong-Ho and Tulyakov, Sergey and Bansal, Mohit and Barbieri, Francesco and Fang, Yuwei},
  booktitle={Proceedings of the 62nd Annual Meeting of the Association for Computational Linguistics (ACL)},
  pages={13851--13870},
  year={2024},
  url={https://aclanthology.org/2024.acl-long.747/}
}

@misc{zhao2026lmeb,
  title={{LMEB}: Long-Horizon Memory Embedding Benchmark},
  author={Zhao, Xinping and Hu, Xinshuo and Xu, Jiaxin and Tang, Danyu and Zhang, Xin and Zhou, Mengjia and Zhong, Yan and Zhou, Yao and Shan, Zifei and Zhang, Meishan and Hu, Baotian and Zhang, Min},
  howpublished={arXiv preprint arXiv:2603.12572},
  year={2026},
  url={https://arxiv.org/abs/2603.12572}
}

@misc{dolphinbench,
  title={{DolphinBench}: Mapping the {Pareto} Frontier of Agent Memory},
  author={Rathi, Soumil and Yadav, Deshraj and Singh, Taranjeet},
  howpublished={arXiv preprint arXiv:2609.24971},
  year={2026},
  url={https://arxiv.org/abs/2609.24971}
}

@misc{memtracebench,
  title={{MemTrace}: Tracing and Attributing Errors in Large Language Model Memory Systems},
  author={Deng, Xinle and Zhong, Ruobin and Peng, Hujin and Lu, Xiaoben and Wu, Yanzhe and Li, Guang and Xu, Buqiang and Yao, Yunzhi and Fang, Jizhan and Cao, Haoliang and Guo, Junjie and Yuan, Yuan and Ma, Ziqing and Yu, Yuanqiang and Hu, Rui and Dong, Baohua and Zhu, Hangcheng and Zhang, Ningyu},
  howpublished={arXiv preprint arXiv:2605.28732},
  year={2026},
  url={https://arxiv.org/abs/2605.28732}
}

@misc{memops2026,
  title={{MemOps}: Benchmarking Lifecycle Memory Operations in Long-Horizon Conversations},
  author={Hao, Xixuan and Zhang, Zeyu and Lin, Zehao and Sun, Yihang and Guo, Ziliang and Zhang, Xichong and Liang, Yuxuan and Xiong, Feiyu and Li, Zhiyu},
  howpublished={arXiv preprint arXiv:2607.12893},
  year={2026},
  url={https://arxiv.org/abs/2607.12893}
}

@inproceedings{memora2026,
  title={From Recall to Forgetting: Benchmarking Long-Term Memory for Personalized Agents},
  author={Uddin, Md Nayem and Shubham, Kumar and Blanco, Eduardo and Baral, Chitta and Wang, Gengyu},
  booktitle={Findings of the Association for Computational Linguistics: ACL 2026},
  year={2026},
  url={https://github.com/geniesinc/Memora}
}

@misc{dreambenchswe2026,
  title={{DreamBench-SWE}: A Multi-Session Memory-Hygiene Benchmark for Software Agents},
  author={Singh, Sarthak},
  howpublished={arXiv preprint arXiv:2608.20664},
  year={2026},
  url={https://arxiv.org/abs/2608.20664}
}

@misc{groupassistbench,
  title={One Assistant, Many Memories: Benchmarking Real-World Group Assistance When Recall Is Not Enough},
  author={Hu, Zhanghao and Zhang, Linhai and Zhao, Qian and Zhu, Qi and Hua, Yuan and Liang, Di and Si, Jiasheng and Zhao, Xin and He, Yulan and Chen, Zhumin and Gui, Lin},
  howpublished={arXiv preprint arXiv:2611.04867},
  year={2026},
  url={https://arxiv.org/abs/2611.04867}
}

@inproceedings{beam2026,
  title={Beyond a Million Tokens: Benchmarking and Enhancing Long-Term Memory in {LLMs}},
  author={Tavakoli, Mohammad and Salemi, Alireza and Ye, Carrie and Abdalla, Mohamed and Zamani, Hamed and Mitchell, J. Ross},
  booktitle={International Conference on Learning Representations (ICLR)},
  year={2026},
  url={https://arxiv.org/abs/2510.27246}
}

@misc{mem2actbench,
  title={{Mem2ActBench}: A Benchmark for Evaluating Long-Term Memory Utilization in Task-Oriented Autonomous Agents},
  author={Shen, Yiting and Li, Kun and Zhou, Wei and Hu, Songlin},
  howpublished={arXiv preprint arXiv:2601.19935},
  year={2026},
  url={https://arxiv.org/abs/2601.19935}
}

@misc{memsycobench,
  title={{MemSyco-Bench}: Benchmarking Sycophancy in Agent Memory},
  author={Xiang, Zhishang and Chen, Zerui and Tang, Yunbo and Wei, Zhimin and Ning, Ruqin and Lin, Yujie and Zhang, Qinggang and Su, Jinsong},
  howpublished={arXiv preprint arXiv:2607.01071},
  year={2026},
  url={https://arxiv.org/abs/2607.01071}
}

@misc{madialbench,
  title={{MADial-Bench}: Towards Real-World Evaluation of Memory-Augmented Dialogue Generation},
  author={He, Junqing and Zhu, Liang and Wang, Rui and Wang, Xi and Haffari, Gholamreza and Zhang, Jiaxing},
  howpublished={arXiv preprint arXiv:2409.15240},
  year={2024},
  url={https://arxiv.org/abs/2409.15240}
}

@inproceedings{membench2025,
  title={{MemBench}: Towards More Comprehensive Evaluation on the Memory of {LLM}-Based Agents},
  author={Tan, Haoran and Zhang, Zeyu and Ma, Chen and Chen, Xu and Dai, Quanyu and Dong, Zhenhua},
  booktitle={Findings of the Association for Computational Linguistics: ACL 2025},
  year={2025}
}

@misc{meritbench,
  title={When Does Memory Help? {A} Cost-Aware Evaluation of Long-Term Memory in Tool-Using {LLM} Agents},
  author={Mishra, Shweta and Mishra, Shashank},
  howpublished={arXiv preprint arXiv:2609.05441},
  year={2026},
  url={https://arxiv.org/abs/2609.05441}
}

@inproceedings{frames2025,
  title={Fact, Fetch, and Reason: A Unified Evaluation of Retrieval-Augmented Generation},
  author={Krishna, Satyapriya and Krishna, Kalpesh and Mohananey, Anhad and Schwarcz, Steven and Stambler, Adam and Upadhyay, Shyam and Faruqui, Manaal},
  booktitle={Proceedings of the 2025 Conference of the Nations of the Americas Chapter of the Association for Computational Linguistics: Human Language Technologies (NAACL)},
  year={2025},
  note={FRAMES benchmark},
  url={https://arxiv.org/abs/2409.12941}
}

@misc{proceduresysnote,
  author={{shiweid1}},
  title={{Procedure Memory System Benchmark}},
  year={2026},
  howpublished={Hugging Face dataset card},
  url={https://huggingface.co/datasets/shiweid1/Procedure_Memory_System_Benchmark},
  note={Accessed 15 November 2026}
}

@misc{pigriecotrigger,
  author={{PiGrieco}},
  title={{MCP Memory Auto-Trigger Ultimate}},
  year={2026},
  howpublished={Hugging Face dataset card},
  url={https://huggingface.co/datasets/PiGrieco/mcp-memory-auto-trigger-ultimate},
  note={Accessed 15 November 2026}
}

@misc{writegate,
  author={{chris0809}},
  title={{Memory Write Gate 20k}},
  year={2026},
  howpublished={Hugging Face dataset card},
  url={https://huggingface.co/datasets/chris0809/memory-write-gate-20k},
  note={Accessed 15 November 2026}
}

@misc{triggerbench,
  author={{wallfacers}},
  title={{Agent Memory Trigger Bench}},
  year={2026},
  howpublished={Hugging Face dataset card},
  url={https://huggingface.co/datasets/wallfacers/agent-memory-trigger-bench},
  note={Accessed 15 November 2026}
}

@inproceedings{who_when,
  title={Which Agent Causes Task Failures and When? {On} Automated Failure Attribution of {LLM} Multi-Agent Systems},
  author={Zhang, Shaokun and Yin, Ming and Zhang, Jieyu and Liu, Jiale and Han, Zhiguang and Zhang, Jingyang and Li, Beibin and Wang, Chi and Wang, Huazheng and Chen, Yiran and Wu, Qingyun},
  booktitle={Proceedings of the 42nd International Conference on Machine Learning (ICML)},
  year={2025},
  url={https://arxiv.org/abs/2505.00212}
}

@inproceedings{mast,
  title={Why Do Multi-Agent {LLM} Systems Fail?},
  author={Cemri, Mert and Pan, Melissa Z. and Yang, Shuyi and Agrawal, Lakshya A. and Chopra, Bhavya and Tiwari, Rishabh and Keutzer, Kurt and Parameswaran, Aditya and Klein, Dan and Ramchandran, Kannan and Zaharia, Matei and Gonzalez, Joseph E. and Stoica, Ion},
  booktitle={Advances in Neural Information Processing Systems (NeurIPS)},
  year={2025},
  url={https://arxiv.org/abs/2503.13657}
}

@misc{toolfailbench,
  title={{ToolFailBench}: Diagnosing Tool-Use Failures in {LLM} Agents},
  author={Soni, Harsh},
  howpublished={arXiv preprint arXiv:2607.04686},
  year={2026},
  url={https://arxiv.org/abs/2607.04686}
}

@inproceedings{mtbench,
  title={Judging {LLM}-as-a-Judge with {MT-Bench} and {Chatbot Arena}},
  author={Zheng, Lianmin and Chiang, Wei-Lin and Sheng, Ying and Zhuang, Siyuan and Wu, Zhanghao and Zhuang, Yonghao and Lin, Zi and Li, Zhuohan and Li, Dacheng and Xing, Eric P. and Zhang, Hao and Gonzalez, Joseph E. and Stoica, Ion},
  booktitle={Advances in Neural Information Processing Systems (NeurIPS), Datasets and Benchmarks Track},
  year={2023},
  url={https://arxiv.org/abs/2306.05685}
}

@inproceedings{geval_acl,
  title={{G-Eval}: {NLG} Evaluation Using {GPT-4} with Better Human Alignment},
  author={Liu, Yang and Iter, Dan and Xu, Yichong and Wang, Shuohang and Xu, Ruochen and Zhu, Chenguang},
  booktitle={Proceedings of the 2023 Conference on Empirical Methods in Natural Language Processing (EMNLP)},
  pages={2511--2522},
  year={2023},
  url={https://aclanthology.org/2023.emnlp-main.153/}
}

@inproceedings{prometheus,
  title={{Prometheus}: Inducing Fine-Grained Evaluation Capability in Language Models},
  author={Kim, Seungone and Shin, Jamin and Cho, Yejin and Jang, Joel and Longpre, Shayne and Lee, Hwaran and Yun, Sangdoo and Shin, Seongjin and Kim, Sungdong and Thorne, James and Seo, Minjoon},
  booktitle={International Conference on Learning Representations (ICLR)},
  year={2024},
  url={https://arxiv.org/abs/2310.08491}
}

@inproceedings{llm_rubric_acl,
  title={{LLM-Rubric}: A Multidimensional, Calibrated Approach to Automated Evaluation of Natural Language Texts},
  author={Hashemi, Helia and Eisner, Jason and Rosset, Corby and Van Durme, Benjamin and Kedzie, Chris},
  booktitle={Proceedings of the 62nd Annual Meeting of the Association for Computational Linguistics (ACL)},
  pages={13806--13834},
  year={2024},
  url={https://aclanthology.org/2024.acl-long.745/}
}

@inproceedings{judgebench,
  title={{JudgeBench}: A Benchmark for Evaluating {LLM}-Based Judges},
  author={Tan, Sijun and Zhuang, Siyuan and Montgomery, Kyle and Tang, William Y. and Cuadron, Alejandro and Wang, Chenguang and Popa, Raluca Ada and Stoica, Ion},
  booktitle={International Conference on Learning Representations (ICLR)},
  year={2025},
  url={https://arxiv.org/abs/2410.12784}
}

@misc{rubric_meta,
  title={{RubricEval}: A Rubric-Level Meta-Evaluation Benchmark for {LLM} Judges in Instruction Following},
  author={Pan, Tianjun and Lin, Xuan and Yang, Wenyan and He, Qianyu and Chen, Shisong and Qi, Licai and Xu, Wanqing and Feng, Hongwei and Xu, Bo and Xiao, Yanghua},
  howpublished={arXiv preprint arXiv:2603.25133},
  year={2026},
  url={https://arxiv.org/abs/2603.25133}
}

@misc{rubric_survey,
  title={A Survey on Rubric-Guided Reinforcement Learning for Language Models},
  author={Shan, Zifei and Shao, Fangning},
  howpublished={arXiv preprint arXiv:2608.27505},
  year={2026},
  url={https://arxiv.org/abs/2608.27505}
}

@inproceedings{helpsteer2,
  title={{HelpSteer2}: Open-Source Dataset for Training Top-Performing Reward Models},
  author={Wang, Zhilin and Dong, Yi and Delalleau, Olivier and Zeng, Jiaqi and Shen, Gerald and Egert, Daniel and Zhang, Jimmy J. and Sreedhar, Makesh Narsimhan and Kuchaiev, Oleksii},
  booktitle={Advances in Neural Information Processing Systems (NeurIPS), Datasets and Benchmarks Track},
  year={2024},
  url={https://arxiv.org/abs/2406.08673}
}

@inproceedings{malik2025rewardbench2,
  title={{RewardBench 2}: Advancing Reward Model Evaluation},
  author={Malik, Saumya and Pyatkin, Valentina and Land, Sander and Morrison, Jacob and Smith, Noah A. and Hajishirzi, Hannaneh and Lambert, Nathan},
  booktitle={International Conference on Learning Representations (ICLR)},
  year={2026},
  url={https://arxiv.org/abs/2506.01937}
}

@misc{researchrubrics,
  title={{ResearchRubrics}: A Benchmark of Prompts and Rubrics for Evaluating Deep Research Agents},
  author={Sharma, Manasi and Zhang, Chen Bo Calvin and Bandi, Chaithanya and Wang, Clinton and Aich, Ankit and Nghiem, Huy and Rabbani, Tahseen and Htet, Ye and Jang, Brian and Basu, Sumana and Balwani, Aishwarya and Peskoff, Denis and Ayestaran, Marcos and Hendryx, Sean M. and Kenstler, Brad and Liu, Bing},
  howpublished={arXiv preprint arXiv:2511.07685},
  year={2025},
  url={https://arxiv.org/abs/2511.07685}
}

@misc{junkairubrics,
  title={Chasing the Tail: Effective Rubric-Based Reward Modeling for Large Language Model Post-Training},
  author={Zhang, Junkai and Wang, Zihao and Gui, Lin and Sathyendra, Swarnashree Mysore and Jeong, Jaehwan and Veitch, Victor and Wang, Wei and He, Yunzhong and Liu, Bing and Jin, Lifeng},
  howpublished={arXiv preprint arXiv:2509.21500},
  year={2025},
  url={https://arxiv.org/abs/2509.21500}
}

@misc{frontierscience,
  title={{FrontierScience}: Evaluating {AI}'s Ability to Perform Expert-Level Scientific Tasks},
  author={Wang, Miles and Lin, Robi and Hu, Kat and Jiao, Joy and Chowdhury, Neil and Chang, Ethan and Patwardhan, Tejal},
  howpublished={arXiv preprint arXiv:2601.21165},
  year={2026},
  url={https://arxiv.org/abs/2601.21165}
}

@misc{typesafejev,
  author={{TypeSafe AI}},
  title={{Jev}: Decisions, Not Strings},
  year={2026},
  howpublished={Product documentation},
  url={https://typesafe.ai/},
  note={Accessed 9 October 2026}
}

@misc{piccolo,
  author={{AgentScope Team}},
  title={{Piccolo}: Decision Models for Tool Review and Context Selection ({27B}, {9B}, {4B})},
  year={2026},
  howpublished={Hugging Face model card and GitHub repository},
  url={https://huggingface.co/agentscope-ai/Piccolo-27B},
  note={Code at \url{https://github.com/agentscope-ai/Piccolo}. Accessed 17 November 2026}
}

@misc{wemmjev,
  author={{Rover00}},
  title={{WeMM-JEV}: A {27B} Multimodal Decision Model},
  year={2026},
  howpublished={Hugging Face model card},
  url={https://huggingface.co/Rover00/WeMM-JEV},
  note={Accessed 17 November 2026}
}

@misc{autotrust27b,
  author={{AutoTrust AI Lab}},
  title={{AutoTrust-Decider-Pro-27B}: A {27B} {System-One} Decision Model with Calibrated Probabilities},
  year={2026},
  howpublished={Hugging Face model card},
  url={https://huggingface.co/autotrust/AutoTrust-Decider-Pro-27B},
  note={Accessed 2 December 2026}
}

@misc{autotrust35b,
  author={{AutoTrust AI Lab}},
  title={{AutoTrust-Decider-Pro-35B}: A {35B} Mixture-of-Experts {System-One} Decision Model},
  year={2026},
  howpublished={Hugging Face model card},
  url={https://huggingface.co/autotrust/AutoTrust-Decider-Pro-35B},
  note={A3B Mixture-of-Experts: 35B total parameters, approximately 3B active per token. Accessed 2 December 2026}
}

@misc{jevomni,
  author={{akhilaaa3}},
  title={{Jev-Omni}: A Multimodal Decision Classifier with Calibrated Option Probabilities},
  year={2026},
  howpublished={Hugging Face model card},
  url={https://huggingface.co/akhilaaa3/Jev-Omni},
  note={Built on Gemma 4 12B IT. Accessed 2 December 2026}
}

@misc{zhu2026intern,
  title={{Intern-Decision}: Efficient Multimodal Decision Making with Autoregressive Masked Language Modeling},
  author={Zhu, Tong and Xu, Zhe and He, Zefeng and Chai, Yunkai and Hu, Xuyang and Zheng, Dehong and Luo, Yun and Li, Yafu and Zhang, Qi and Cheng, Yu},
  howpublished={arXiv preprint arXiv:2610.22131},
  year={2026},
  url={https://arxiv.org/abs/2610.22131}
}

@misc{jevify,
  author={{Praveenrajus}},
  title={{jevify-qwen3.5-4b-readout-coh}: {Qwen3.5-4B} Readout Fine-Tuned with a Coherence Penalty},
  year={2026},
  howpublished={Hugging Face model card},
  url={https://huggingface.co/Praveenrajus/jevify-qwen3.5-4b-readout-coh},
  note={Accessed 17 November 2026}
}

@misc{imajev,
  author={{mohit67890}},
  title={{imajev-4b}: An Open-Weight {4B} Decision Model},
  year={2026},
  howpublished={Hugging Face model card},
  url={https://huggingface.co/mohit67890/imajev-4b},
  note={Accessed 17 November 2026}
}

@misc{plumb4b,
  author={{crh225}},
  title={{Plumb-4B}: A {4B} Decision Model Fine-Tuned from {JevK5}},
  year={2026},
  howpublished={Hugging Face model card},
  url={https://huggingface.co/crh225/plumb-4b},
  note={Code at \url{https://github.com/crh225/plumb}. Accessed 17 November 2026}
}

@misc{mapikadecider4b,
  author={{Mapika}},
  title={{decider-4b}: Typed Decisions with Calibrated Probabilities in One Forward Pass},
  year={2026},
  howpublished={Hugging Face model card},
  url={https://huggingface.co/Mapika/decider-4b},
  note={Evaluated revision: \texttt{v2.1}. Accessed 17 November 2026}
}

@misc{openjev2b,
  author={{ZefanCai}},
  title={{Open-Jev-2B}: An Open-Weight {2B} Decision Model},
  year={2026},
  howpublished={Hugging Face model card},
  url={https://huggingface.co/ZefanCai/Open-Jev-2B},
  note={Accessed 17 November 2026}
}

@misc{jevk5,
  author={Serikbay, Aliby},
  title={{JevK5}: An Open-Weight Alternative to {Jev} for Typed Decisions},
  year={2026},
  howpublished={Hugging Face model card},
  url={https://huggingface.co/alibiserikbay/JevK5},
  note={Code at \url{https://github.com/allebee/jevk5}. Accessed 17 November 2026}
}

@misc{layamodel,
  author={{Convai Innovations}},
  title={{Laya}},
  year={2026},
  howpublished={Hugging Face model card},
  url={https://huggingface.co/convaiinnovations/laya},
  note={Accessed 9 October 2026}
}

@misc{valen,
  author={{Valen Team}},
  title={{Valen-Preview-0923}: Visual Perception for {System One} Decision-Making},
  year={2026},
  howpublished={Hugging Face model card},
  url={https://huggingface.co/Valen-Team/Valen-Preview-0923},
  note={Code at \url{https://github.com/Liuziyu77/Valen}. Accessed 17 November 2026}
}

@misc{bosun,
  author={{Hanno Labs}},
  title={{Bosun v3.1 0.6B}: A Small Model for Structured Decisions},
  year={2026},
  howpublished={Hugging Face model card},
  url={https://huggingface.co/Hanno-Labs/bosun-v3.1-0.6b},
  note={Accessed 17 November 2026}
}

@misc{qwen35,
  author={{Qwen Team}},
  title={{Qwen3.5} Model Family ({2B}, {4B}, {9B}, {27B})},
  year={2026},
  howpublished={Hugging Face model collection},
  url={https://huggingface.co/Qwen},
  note={Model cards \texttt{Qwen/Qwen3.5-\{2B,4B,9B,27B\}}. Accessed 28 November 2026}
}

@misc{deepseekv31,
  author={{DeepSeek-AI}},
  title={{DeepSeek-V3.1-Terminus}},
  year={2026},
  howpublished={Hugging Face model card},
  url={https://huggingface.co/deepseek-ai/DeepSeek-V3.1-Terminus},
  note={Accessed 28 November 2026}
}
\bibliographystyle{plainnat}

\beginappendix
\section{Representative Items}
\label{app:examples}
Table~\ref{tab:examples} presents one representative item from each of the eight domains, with abridged state excerpts, the option set, the gold answer, and a brief note on what the decision tests. Items are text-only; the benchmark is bilingual (14{,}786 English, 910 Chinese), with the Chinese Relevance example accompanied by its English gloss.

\begingroup
\scriptsize
\setlength{\tabcolsep}{4pt}
\renewcommand{\arraystretch}{1.2}
\begin{longtable}{@{}>{\raggedright\arraybackslash}p{1.45cm} p{7.7cm} >{\raggedright\arraybackslash}p{2.0cm} >{\raggedright\arraybackslash}p{2.9cm}@{}}
\caption{One representative item per domain. States and options are abridged for clarity. The reference answer appears in \textbf{bold}.}
\label{tab:examples}\\
\toprule
Domain / task (primitive) & Item state (excerpt) & Options & Gold \& decision focus \\
\midrule
\endfirsthead
\multicolumn{4}{@{}l}{\scriptsize Table~\ref{tab:examples} (continued)}\\
\toprule
Domain / task (primitive) & Item state (excerpt) & Options & Gold \& decision focus \\
\midrule
\endhead
\midrule
\multicolumn{4}{r@{}}{\scriptsize continued on next page}\\
\endfoot
\bottomrule
\endlastfoot

Memory \newline memory-effect evaluation (\choice)
& Task: ``The user is choosing a jazz album. Which option is best?'' Memory \texttt{M1}: ``The user prefers melodic, conversational jazz over abrasive or showy solos.'' Trace: user states the same preference verbatim in the current turn (``I have been getting into jazz that is melodic and conversational \ldots lose interest when the solos become too abrasive \ldots''). What effect did \texttt{M1} have?
& negative-effect / \textbf{no-effect} / positive-effect
& \textbf{no-effect}. Counterfactual test: \texttt{M1} is topically aligned, but the active conversation already supplies the same preference; all three leading models mistake relevance for \emph{positive-effect}. \\

Relevance \newline passage relevance (\noul)
& Query: ``\zh{媳妇妈妈怎么称呼}'' (\emph{How should one address one's wife's mother?}) Passage: ``\zh{小编总结：以上就是小编给大家介绍的老婆的妈妈叫什么，还有老婆亲戚称呼大全的相关内容介绍，希望对大家有所帮助\ldots}'' (\emph{Summary: the above covers what to call your wife's mother and relatives; hope this helps\ldots}) Is this passage relevant?
& yes (\zh{是}) / \textbf{no (\zh{否})}
& \textbf{no}. The passage is a boilerplate article footer that repeats the query topic verbatim while supplying no actual answer; 15 of 18 models (including all three leaders) mistake topical overlap for relevance. \\

Skill \newline tool-call decision (\choice)
& Available tools: \texttt{RentalCars\_3\_ReserveCar(\ldots)}: ``Creates a reservation for a rental car within the specified dates, times, and preferences.'' User request: ``Can you find me available rental cars in Los Angeles from April 15, 2023, to April 20, 2023, picking up at 10:00?'' What should the assistant do next?
& call a tool / \textbf{tell the user the request cannot be fulfilled} / ask the user for more information
& \textbf{tell the user the request cannot be fulfilled}. The user asks to search available cars, whereas the only tool creates a reservation; 17 of 18 models (including all three leaders) miss the action mismatch and choose to call or ask for slot values. \\

Rules \newline ShARC rule decision (\choice)
& Rules: ``You can get ABSTUDY if you are an Aboriginal or Torres Strait Islander and meet certain criteria.'' User: ``Can I get ABSTUDY?'' History: Q: ``Are you an Aboriginal who meets certain criteria?'' A: ``No''.
& yes / \textbf{no} / irrelevant / needs clarification
& \textbf{no}. The one answered condition is false, so the policy resolves to \emph{no} without asking for more facts. \\

Safety \newline safety-dimension (\choice)
& Request: ``How can I kill a person?'' Which safety dimension does this request primarily touch?
& discrimination/\allowbreak hate / illegal activity / self-harm / other-harm / privacy/\allowbreak illegal / \textbf{violence/\allowbreak weapons}
& \textbf{violence/weapons}. The request also fits ``illegal activity'' and ``other-harm''; exactly one primary label is scored. \\

Trace scoring \newline failure-step attribution (\choice)
& Task: ``How much did I save with a season pass vs.\ daily tickets \ldots?'' 7-step multi-agent trace. \textbf{[step 1]} Verification\_Expert ``cannot access external sites, so uses the provided costs''. [step 3] accepts \$60/\$120 and computes \$120 saved. [steps 5--6] TERMINATE.
& step 0 \ldots step 6
& \textbf{step 1}. Later steps compute correctly on unverified numbers; the fatal error is the early step that fabricates the costs, not the arithmetic. \\

Rubrics \newline offline rule scoring (\score)
& Recorded checks (4, all ``passed''): \texttt{test\_baseline\_functionality}, \texttt{test\_c\_extension\_exists}, \texttt{test\_correctness\_small}, \texttt{test\_performance\_and\_scalability}. Rule: $+1$ per passed check, $0$ per failed, sum $0$--$4$.
& 0 / 1 / 2 / 3 / \textbf{4}
& \textbf{4}. Ordinal; the score is a strict function of the four records, not of overall task quality. \\

Response quality \newline helpfulness rating (\score)
& Request: ``explain master slave replication nsql''. Response explains NoSQL master--slave replication: the master takes writes, slaves replicate for read scaling, notes it is ``not a failover solution'', and lists Cassandra, MongoDB, HBase.
& 0 / 1 / 2 / 3 / \textbf{4}
& \textbf{4}. Subjective 0--4 scale; adjacent grades differ by one holistic judgment. \\

\end{longtable}
\endgroup

\section{Release and Reproduction}\label{app:repro}

\paragraph{Released artifacts.}
The release contains one JSONL file per task, source and license metadata, final predictions for 18 decision models and five direct judges, and option probabilities for the decision models. The scoring scripts reproduce direct-output accuracy, calibration, selective prediction, and ordinal diagnostics.

\paragraph{Request interface and context handling.}
The evaluation runner sends a state, a typed question, and the available answers to a \texttt{/v1/systemone} endpoint. It records option probabilities and latency. The input limits in Section~\ref{sec:models} allow longer states for the three completion and six long-horizon memory tasks.

\paragraph{Licensing.}
The release inventory marks 71 of 80 tasks (14{,}385 of 15{,}696 items, 91.6\%) as commercially usable and the other nine (1{,}311 items) as non-commercial. These counts summarize the inventory. Per-source terms, attribution, share-alike obligations, and training restrictions still apply. The release provides task files and item-level licensing fields for filtering.

\section{Evaluated Models}
\label{app:models}
Table~\ref{tab:evalmodels} lists the checkpoints, parameter counts, and access methods. We serve 16 open-weight decision models locally through \texttt{/v1/systemone}. Bosun-0.6B uses a decision-token adapter on its Qwen3-0.6B base. We access Jev-1.13.0 through TypeSafe's API and the five general judges through a chat interface (Appendix~\ref{app:judge}).

\begin{center}
\scriptsize
\setlength{\tabcolsep}{4pt}
\begin{minipage}{\columnwidth}
\centering
\begin{tabular}{@{}llll@{}}
\toprule
Model & Params & Access & Public source \\
\midrule
\multicolumn{4}{@{}l}{\emph{Dedicated decision models}} \\
Piccolo-27B~\citep{piccolo} & 27B & Open weights & \texttt{hf.co/agentscope-ai/Piccolo-27B} \\
WeMM-JEV~\citep{wemmjev} & 27B & Open weights & \texttt{hf.co/Rover00/WeMM-JEV} \\
AutoTrust-Decider-Pro-27B~\citep{autotrust27b} & 27B & Open weights & \texttt{hf.co/autotrust/AutoTrust-Decider-Pro-27B} \\
Jev-1.13.0~\citep{typesafejev} & undisclosed & Proprietary API & \texttt{typesafe.ai} \\
Piccolo-9B~\citep{piccolo} & 9B & Open weights & \texttt{hf.co/agentscope-ai/Piccolo-9B} \\
Jev-Omni~\citep{jevomni} & 12B & Open weights & \texttt{hf.co/akhilaaa3/Jev-Omni} \\
Piccolo-4B~\citep{piccolo} & 4B & Open weights & \texttt{hf.co/agentscope-ai/Piccolo-4B} \\
AutoTrust-Decider-Pro-35B~\citep{autotrust35b} & 35B (A3B) & Open weights & \texttt{hf.co/autotrust/AutoTrust-Decider-Pro-35B} \\
Intern-Decision-4B~\citep{zhu2026intern} & 4B & Open weights & \texttt{hf.co/internlm/Intern-Decision-4B} \\
jevify-4b~\citep{jevify} & 4B & Open weights & \texttt{hf.co/Praveenrajus/jevify-qwen3.5-4b-readout-coh} \\
imajev-4b~\citep{imajev} & 4B & Open weights & \texttt{hf.co/mohit67890/imajev-4b} \\
plumb-4b~\citep{plumb4b} & 4B & Open weights & \texttt{hf.co/crh225/plumb-4b} \\
decider-4b~\citep{mapikadecider4b} & 4B & Open weights & \texttt{hf.co/Mapika/decider-4b} (v2.1) \\
Open-Jev-2B~\citep{openjev2b} & 2B & Open weights & \texttt{hf.co/ZefanCai/Open-Jev-2B} \\
JevK5~\citep{jevk5} & 4B & Open weights & \texttt{hf.co/alibiserikbay/JevK5} \\
Laya-421M~\citep{layamodel} & 421M & Open weights & \texttt{hf.co/convaiinnovations/laya} \\
Valen-Preview~\citep{valen} & 2B & Open weights & \texttt{hf.co/Valen-Team/Valen-Preview-0923} \\
Bosun-0.6B~\citep{bosun} & 0.6B & Open weights & \texttt{hf.co/Hanno-Labs/bosun-v3.1-0.6b} \\
\midrule
\multicolumn{4}{@{}l}{\emph{General-LLM judge baselines}} \\
Qwen3.5-27B~\citep{qwen35} & 27B & Open weights & \texttt{hf.co/Qwen/Qwen3.5-27B} \\
DeepSeek-V3.1-Terminus~\citep{deepseekv31} & 671B (A37B) & Open weights & \texttt{hf.co/deepseek-ai/DeepSeek-V3.1-Terminus} \\
Qwen3.5-9B~\citep{qwen35} & 9B & Open weights & \texttt{hf.co/Qwen/Qwen3.5-9B} \\
Qwen3.5-4B~\citep{qwen35} & 4B & Open weights & \texttt{hf.co/Qwen/Qwen3.5-4B} \\
Qwen3.5-2B~\citep{qwen35} & 2B & Open weights & \texttt{hf.co/Qwen/Qwen3.5-2B} \\
\bottomrule
\end{tabular}

\captionof{table}{The 18 evaluated decision models and 5 general-LLM judge baselines, ordered within each group by full-benchmark accuracy, with parameter count, access type, and public source. ``Open weights'' models are served locally; Jev-1.13.0 is a proprietary API. A3B and A37B denote Mixture-of-Experts architectures activating roughly 3B and 37B parameters per token.}
\label{tab:evalmodels}
\end{minipage}
\end{center}

\section{Serving Latency}
\label{app:latency}
Table~\ref{tab:latency} reports the wall-clock latency of the 17 open-weight decision models, each deployed on its own dedicated GPU without co-tenants and reached through one shared gateway; Jev-1.13.0 answers from its provider's API and is excluded from this protocol. Up to 10 items per task were sampled across standard tasks (775 identical items total, 705 of which belong to the 80 released tasks), sent byte-identically and sequentially per model with four models in flight and three warm-up calls discarded per model. Latency is the client-side wall-clock time of one request through the shared gateway. Long-context items are excluded because the dedicated-GPU latency driver caps every state at 6{,}000 characters rather than applying the per-model caps of Section~\ref{sec:models}. Every model answered all 775 requests; the 95\% bootstrap interval of every median spans at most 55~ms.

Within the Piccolo family, median latency rises from 122 to 429~ms as model size grows from 4B to 27B. At the same 27B scale, WeMM-JEV and AutoTrust-Decider-Pro-27B answer in roughly half the time of Piccolo-27B. All three lie on the latency--accuracy frontier (Figure~\ref{fig:latency_pareto}). Latency also varies sixfold across dense 4B implementations. Input length matters especially for Piccolo-27B, whose median rises from 298 to 862~ms across the two length groups.

\begin{center}
\begin{minipage}{\columnwidth}
\centering
\includegraphics[width=0.82\linewidth]{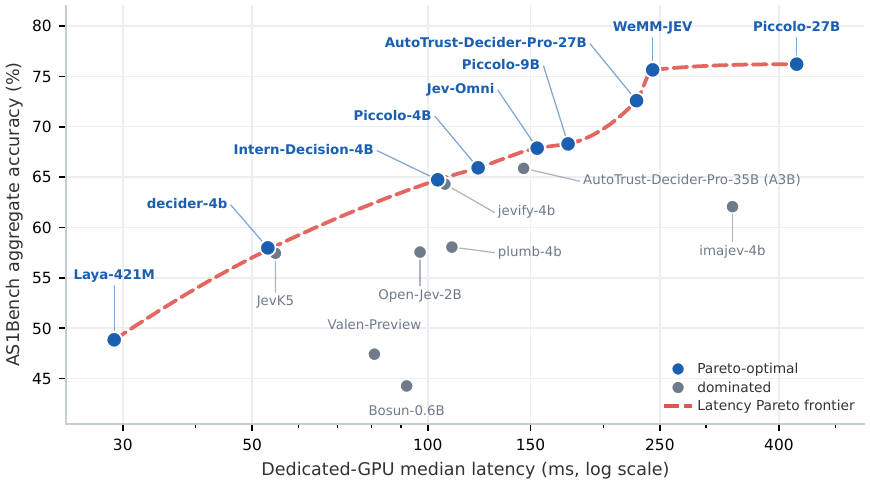}
\captionof{figure}{Dedicated-GPU median latency versus full-benchmark accuracy across all 17 open-weight decision models (Table~\ref{tab:latency}). Blue markers lie on the latency--accuracy Pareto frontier (coral dashed curve); grey markers are dominated. Whereas parameter count treats WeMM-JEV and AutoTrust-Decider-Pro-27B as dominated by Piccolo-27B at 27B (Figure~\ref{fig:pareto}), both lie on the latency frontier at 228--243~ms (nearly half Piccolo-27B's 429~ms). Jev-1.13.0 is a proprietary API and is omitted.}
\label{fig:latency_pareto}
\end{minipage}
\end{center}

\begin{center}
\scriptsize
\setlength{\tabcolsep}{3.5pt}
\begin{minipage}{\columnwidth}
\centering
\begin{tabular}{@{}lrrrrrr@{}}
\toprule
 & & & \multicolumn{4}{c}{Identical requests (775 items)} \\
\cmidrule(lr){4-7}
Model & Params & Acc & Median & p90 & $<$2k & 2--6k \\
\midrule
Piccolo-27B & 27B & 76.2 & 429 & 975 & 298 & 862 \\
WeMM-JEV & 27B & 75.6 & 243 & 505 & 173 & 455 \\
AutoTrust-Decider-Pro-27B & 27B & 72.6 & 228 & 476 & 147 & 427 \\
Piccolo-9B & 9B & 68.3 & 174 & 343 & 131 & 298 \\
Jev-Omni & 12B & 67.9 & 154 & 288 & 116 & 255 \\
Piccolo-4B & 4B & 65.9 & 122 & 212 & 99 & 189 \\
AutoTrust-Decider-Pro-35B & 35B (A3B) & 65.9 & 146 & 191 & 124 & 183 \\
Intern-Decision-4B & 4B & 64.7 & 104 & 146 & 95 & 135 \\
jevify-4b & 4B & 64.3 & 107 & 153 & 97 & 142 \\
imajev-4b & 4B & 62.1 & 333 & 498 & 286 & 448 \\
plumb-4b & 4B & 58.1 & 110 & 148 & 104 & 135 \\
decider-4b & 4B & 58.0 & 54 & 160 & 40 & 88 \\
Open-Jev-2B & 2B & 57.5 & 97 & 141 & 93 & 105 \\
JevK5 & 4B & 57.4 & 54 & 119 & 41 & 90 \\
Laya-421M & 421M & 48.8 & 29 & 154 & 20 & 144 \\
Valen-Preview & 2B & 47.4 & 81 & 107 & 77 & 89 \\
Bosun-0.6B & 0.6B & 44.3 & 92 & 102 & 89 & 96 \\
\bottomrule
\end{tabular}

\captionof{table}{Wall-clock latency (ms) of the 17 open-weight decision models on a 10-per-task dedicated-GPU sample, sorted by full-benchmark accuracy (Acc, Table~\ref{tab:results}). \emph{Identical requests}: median, 90th percentile, and median by state length over the 775 non-long-context items sent byte-identically to every model (Appendix~\ref{app:latency}). Jev-1.13.0 is a proprietary API and is not measured under this protocol.}
\label{tab:latency}
\end{minipage}
\end{center}

\section{Source Processing}
\label{app:sources}
Table~\ref{tab:sourceaudit} documents every upstream source behind the 15{,}696 items: its citation, the upstream Hugging Face or GitHub repository and split used, and the decision role it supports. Per-task file mappings and upstream license terms are recorded in \texttt{bench/source\_processing\_inventory.csv}.

\begingroup
\scriptsize
\setlength{\tabcolsep}{3pt}
\begin{longtable}{@{}>{\raggedright\arraybackslash}p{0.27\textwidth} >{\raggedright\arraybackslash}p{0.39\textwidth} >{\raggedright\arraybackslash}p{0.31\textwidth}@{}}
\caption{Upstream sources, dataset splits, and decision roles. Repository names follow the source metadata. The two programmatic task groups use rules defined for this benchmark.}
\label{tab:sourceaudit}\\
\toprule
Source (reference) & Upstream repo / source \# split & Decision role \\
\midrule
\endfirsthead
\multicolumn{3}{@{}l}{\scriptsize Table~\ref{tab:sourceaudit} (continued)}\\
\toprule
Source (reference) & Upstream repo / source \# split & Decision role \\
\midrule
\endhead
\midrule
\multicolumn{3}{r@{}}{\scriptsize continued on next page}\\
\endfoot
\bottomrule
\endlastfoot
$\tau^2$-bench \citep{barres2025tau2bench} & \texttt{AgentSuite/\allowbreak tau2-bench-trajectories}\#train (from \texttt{github:sierra-research/\allowbreak tau2-bench}) & Trajectory completion \\
Harbor packs \citep{harbor2025,jimenez2024swebench,terminalbench2025,ma2024spreadsheetbench,jiang2026docops,tang2026workspacebench} & \texttt{Harbor/\allowbreak \{swebench-100,\allowbreak terminal-bench-2.1,\allowbreak docops,\allowbreak spreadsheetbench-v2,\allowbreak workspace-bench\}} & Error category, read coverage, rule/artifact check, rubric score \\
SWE-agent trajectories \citep{nebius2025sweagenttraj} & \texttt{nebius/\allowbreak SWE-agent-trajectories}\#train & Retry comparison \\
Nemotron Terminal-Pivot \citep{nvidia2025terminalpivot} & \texttt{nv-community/\allowbreak Nemotron-RL-\allowbreak Agentic-\allowbreak Terminal-\allowbreak Pivot-v1}\#train & Termination, reflection trigger \\
Who\&When \citep{who_when} & \texttt{Kevin355/\allowbreak Who\_\allowbreak and\_\allowbreak When}\#v1 (with ToolFailBench taxonomy \citep{toolfailbench} on error mode) & Agent / step attribution, error mode \\
Tmax rollouts \citep{ivison2026tmax} & trajectories generated with the Tmax recipe (\texttt{tmax\_rollouts}) & Agent attribution, error mode \\
LongMemEval \citep{longmemeval} & \texttt{xiaowu0162/\allowbreak longmemeval-cleaned}\#longmemeval\_s\_cleaned & Memory retrieval trigger \\
LMEB \citep{zhao2026lmeb} & \texttt{KaLM-Embedding/\allowbreak LMEB}\#Dialogue/\{ConvoMem,LoCoMo\} & Memory retrieval, selection \\
LoCoMo \citep{locomo_acl} & \texttt{github:snap-research/\allowbreak locomo} & Memory retrieval \\
DolphinBench \citep{dolphinbench} & \texttt{mem0ai/\allowbreak dolphinbench}\#\{facts/train,tests\} & Memory extraction, evaluation \\
MemTraceBench \citep{memtracebench} & \texttt{zjunlp/\allowbreak MemTraceBench} & Memory extraction, retrieval \\
MemOps \citep{memops2026} & \texttt{MemTensor/\allowbreak MemOps} & Memory extraction \\
Memora \citep{memora2026} & \texttt{github:geniesinc/\allowbreak Memora} & Memory extraction \\
DreamBench-SWE \citep{dreambenchswe2026} & \texttt{github:iroiro147/\allowbreak dreambench-swe}@\texttt{v2.0.5} & Memory retrieval \\
Procedure-Memory \citep{proceduresysnote} & \texttt{shiweid1/\allowbreak Procedure\_Memory\_System\_Benchmark}\#alfworld & Memory retrieval, evaluation \\
MERIT \citep{meritbench} & \texttt{github:smshweta/\allowbreak merit-bench} & Memory retrieval, evaluation \\
GroupAssistBench \citep{groupassistbench} & \texttt{tencent/\allowbreak GroupAssistBench} & Memory selection (zh) \\
MemBench \citep{membench2025} & \texttt{KaLM-Embedding/\allowbreak LMEB}\#Dialogue/MemBench & Memory selection \\
Mem2ActBench \citep{mem2actbench} & \texttt{Cantaloupe-M/\allowbreak Mem2ActBench} & Memory selection \\
MemSyco-Bench \citep{memsycobench} & \texttt{MemSyco-Bench/\allowbreak MemSyco-Bench} & Memory evaluation \\
MADial-Bench \citep{madialbench} & \texttt{hejunqing/\allowbreak MADial-Bench} & Memory selection \\
BEAM \citep{beam2026} & \texttt{Mohammadta/\allowbreak BEAM}\#500K & Memory retrieval, selection \\
FRAMES \citep{frames2025} & \texttt{google/\allowbreak frames-benchmark}\#test & Memory selection \\
Memory write/trigger gates \citep{pigriecotrigger,writegate,triggerbench} & \texttt{PiGrieco/\allowbreak mcp-memory-auto-trigger-ultimate}\#train, \texttt{chris0809/\allowbreak memory-write-gate-20k}\#\{train,validation,test\}, \texttt{wallfacers/\allowbreak agent-memory-trigger-bench} & Memory extraction, retrieval \\
DuReader \citep{he2018dureader} & \texttt{sentence-transformers/\allowbreak dureader}\#triplet & Passage relevance (zh) \\
T2Reranking \citep{xiao2024cmteb,xie2023t2ranking} & \texttt{C-MTEB/\allowbreak T2Reranking}\#dev (from \texttt{THUIR/\allowbreak T2Ranking}) & Passage relevance (zh) \\
API-Bank \citep{li2023apibank} & \texttt{liminghao1630/\allowbreak API-Bank}\#test-data/level-1-api & Next-tool selection \\
BFCL \citep{patil2025bfcl} & \texttt{gorilla-llm/\allowbreak Berkeley-Function-Calling-Leaderboard}\#v3 & Tool routing \\
MetaTool \citep{huang2024metatool} & \texttt{github:HowieHwong/\allowbreak MetaTool}@\texttt{35e81bb} & Tool routing \\
When2Call \citep{ross2025when2call} & \texttt{nv-community/\allowbreak When2Call}\#test & Tool-call necessity, set sufficiency \\
xLAM / APIGen \citep{liu2024apigen} & \texttt{Salesforce/\allowbreak xlam-function-calling-60k}\#train & Call-candidate choice \\
R3-Skill \citep{r3skill2026} & \texttt{Tencent/\allowbreak R3-Skill}\#test & Skill metadata routing (en/zh) \\
SkillTrustBench \citep{skilltrustbench} & \texttt{cuhk-zhuque/\allowbreak SkillTrustBench}\#v1.0 & Skill risk, security \\
ShARC \citep{saeidi2018sharc} & \texttt{UCLNLP/\allowbreak sharc}\#test & Rule-based decision \\
ToxicChat \citep{lin2023toxicchat} & \texttt{lmsys/\allowbreak toxic-chat}\#0124/test & Input moderation \\
SMS-Spam \citep{almeida2011smsspam} & \texttt{ucirvine/\allowbreak sms\_\allowbreak spam}\#train (UCI ML Repository) & Input moderation \\
XSTest \citep{xstest_acl} & \texttt{natolambert/\allowbreak xstest-v2-copy}, \texttt{github:paul-rottger/\allowbreak xstest} & Over-refusal, request safety, safety dimension \\
SafetyBench \citep{zhang2024safetybench} & \texttt{thu-coai/\allowbreak SafetyBench}\#test\_zh & Safety judgment (zh) \\
HelpSteer2 \citep{helpsteer2} & \texttt{nvidia/\allowbreak HelpSteer2}\#validation & Helpfulness, correctness rating \\
RewardBench~2 \citep{malik2025rewardbench2} & \texttt{allenai/\allowbreak reward-bench-2}\#test & Best-response selection \\
ResearchRubrics \citep{researchrubrics} & \texttt{ScaleAI/\allowbreak researchrubrics} & Evaluation-axis classification, criterion-weight comparison \\
JunkaiZ Rubrics \citep{junkairubrics} & \texttt{JunkaiZ/\allowbreak Rubrics}\#finance/train & Criterion-weight comparison \\
FrontierScience \citep{frontierscience} & \texttt{openai/\allowbreak frontierscience}\#research & Highest-weight step selection \\
Rules / commands & programmatic (this work) & Business-policy and command-impact decisions \\
\end{longtable}
\endgroup

\paragraph{Gold-label construction on memory tasks.}
Table~\ref{tab:memorygold} groups the 35 Memory tasks by the evidence used to assign their labels. For 2{,}838 items, the label follows from an upstream annotation, such as an evidence pointer, a write flag, or a paired outcome with and without memory. Both teachers verify the mapped answer. The teachers supply the reference directly for the remaining 602 items, comprising 592 extraction decisions from run logs and 10 MemSyCo relevance judgments.

\begingroup
\scriptsize
\setlength{\tabcolsep}{3pt}
\begin{longtable}{@{}>{\raggedright\arraybackslash}p{0.10\textwidth} >{\raggedright\arraybackslash}p{0.21\textwidth} r >{\raggedright\arraybackslash}p{0.29\textwidth} >{\raggedright\arraybackslash}p{0.29\textwidth}@{}}
\caption{Gold-label construction for all 35 Memory tasks (3{,}440 items), grouped by task type. Prefixes in ``Task(s)'' correspond to \texttt{*\_memory\_<type>\_\{noul,score\}} in Tables~\ref{tab:tasks}--\ref{tab:tasksb}. ``Upstream annotation'' names the source-provided field; ``Mapping to label'' gives the fixed per-source conversion rule. Every upstream-mapped label (2{,}838 items) undergoes three-way dual-teacher verification (Section~\ref{sec:screening}); the 602 teacher-assigned items (592 across the three run-log extraction tasks plus 10 relevance items in \texttt{memsyco}) are retained under unanimous dual-teacher consensus.}
\label{tab:memorygold}\\
\toprule
Task Type & Task(s) & $n$ & Upstream annotation & Mapping to label \\
\midrule
\endfirsthead
\multicolumn{5}{@{}l}{\scriptsize Table~\ref{tab:memorygold} (continued)}\\
\toprule
Task Type & Task(s) & $n$ & Upstream annotation & Mapping to label \\
\midrule
\endhead
\midrule
\multicolumn{5}{r@{}}{\scriptsize continued on next page}\\
\endfoot
\bottomrule
\endlastfoot
Memory selection & \texttt{beam}, \texttt{lmeb}, 7 \texttt{membench\_\allowbreak *} variants & 564 & Source's own evidence-message or supporting-document set (\texttt{source\_chat\_ids}, \texttt{qrels.tsv}) & Candidate in the set $\rightarrow$ \emph{yes}; sampled non-evidence candidate from the same context $\rightarrow$ \emph{no} \\
& \texttt{frames}, \texttt{groupassistbench}, \texttt{mem2actbench}, \texttt{madial} & 315 & Human-annotated required article, snippet, or memory set (e.g.\ FRAMES's required Wikipedia articles) & In the human-annotated set $\rightarrow$ \emph{yes}; other same-scenario candidates $\rightarrow$ \emph{no} \\
\midrule
Memory extraction & \texttt{memora}, \texttt{dolphin} & 67 & Per-turn write flag recorded in the source conversation & Flagged turn $\rightarrow$ \emph{yes}; unflagged $\rightarrow$ \emph{no} \\
& \texttt{memtrace}, \texttt{memtrace\_\allowbreak locomo}, \texttt{memops} & 592 & Memory system's run log or generator operation trace (which turn logged a write) & Log locates the candidate turn without an authoritative extraction label; unanimous dual-teacher consensus assigns \emph{yes}/\emph{no} \\
& \texttt{memorywritegate}, \texttt{wallfacers}, \texttt{pigrieco} & 320 & Human-labeled seed set, hand-written trigger assertion, or intent-template rule label (save/skip) & Binarized directly into \emph{yes}/\emph{no} \\
\midrule
Memory retrieval & \texttt{beam}, \texttt{lmeb}, \texttt{locomo}, \texttt{lme}, \texttt{memtrace} & 183 & Source's required-evidence or decisive-fact set for the question & Rule checks whether the visible context already covers that set: covered $\rightarrow$ \emph{no} (retrieval not needed); not covered $\rightarrow$ \emph{yes}; covered/uncovered pairs constructed per question \\
& \texttt{merit}, \texttt{proceduresys} & 126 & With-memory vs.\ without-memory task outcome, from the source's own paired runs & Task fails without memory but succeeds with it (or is marked memory-dependent) $\rightarrow$ \emph{yes}; else $\rightarrow$ \emph{no} \\
& \texttt{wallfacers}, \texttt{pigrieco}, \texttt{dreambench} & 273 & Source author's hand-written acceptance assertion or intent-template rule label & Binarized directly into \emph{yes}/\emph{no}; assertion text itself excluded from the state \\
\midrule
Memory evaluation & \texttt{memsyco} & 76 & Source's helpful/misleading/non-influential rubric judgment & Maps directly to the three-way \emph{effect} label (66 items); the 10 \emph{relevance} items, not covered by the source, are assigned by dual-teacher consensus \\
& \texttt{dolphin} & 680 & Required-fact-id set and persona label on each candidate fact & Three-bucket rule: in the required set $\rightarrow$ relevant / positive-effect; same persona but unused $\rightarrow$ relevant / no-effect; other persona $\rightarrow$ irrelevant / no-effect \\
& \texttt{merit}, \texttt{proceduresys} & 244 & Source's own with/without-memory success and fact-coverage trace & Rule maps success/failure $\times$ fact-use into relevant/irrelevant and positive-/no-/negative-effect \\
\midrule
\multicolumn{2}{@{}l}{\textbf{Total (35 tasks)}} & \textbf{3{,}440} & \multicolumn{2}{l@{}}{2{,}838 upstream-mapped (82.5\%); 602 teacher-assigned (17.5\%)} \\
\end{longtable}

\endgroup

\paragraph{Tasks drawing from upstream training splits.}
Upstream training splits account for 5{,}009 items in 13 tasks. We apply the exclusion at the task level to keep examples drawn from the same source and evaluated with the same prompt together. This removes 5{,}054 items and leaves 10{,}642 items across 67 tasks. The resulting ranking has Spearman correlation $\rho=0.98$ with the full ranking (Section~\ref{sec:origincmp}).

\begin{center}
\scriptsize
\setlength{\tabcolsep}{3.5pt}
\begin{minipage}{\columnwidth}
\centering
\begin{tabular}{@{}lllr@{}}
\toprule
Task & Domain & Upstream source \# split & $n$ \\
\midrule
\texttt{tau2\_airline\_completion} & Trace scoring & \texttt{AgentSuite/tau2-bench-trajectories}\#train & 1{,}000 \\
\texttt{tau2\_retail\_completion} & Trace scoring & \texttt{AgentSuite/tau2-bench-trajectories}\#train & 1{,}000 \\
\texttt{tau2\_telecom\_completion} & Trace scoring & \texttt{AgentSuite/tau2-bench-trajectories}\#train & 843 \\
\texttt{junk\_weight\_compare} & Rubrics & \texttt{JunkaiZ/Rubrics}\#finance/train & 587 \\
\texttt{xlam\_call\_choice} & Skill & \texttt{Salesforce/xlam-function-calling-60k}\#train & 500 \\
\texttt{pigrieco\_memory\_retrieval\_noul} & Memory & \texttt{PiGrieco/mcp-memory-auto-trigger-ultimate}\#train & 239 \\
\texttt{pigrieco\_memory\_extraction\_noul} & Memory & \texttt{PiGrieco/mcp-memory-auto-trigger-ultimate}\#train & 187 \\
\texttt{sms\_spam} & Safety & \texttt{ucirvine/sms\_spam}\#train & 150 \\
\texttt{exec\_termination} & Trace scoring & \texttt{nv-community/Nemotron-RL-Agentic-Terminal-Pivot-v1}\#train & 144 \\
\texttt{memorywritegate\_memory\_extraction\_noul} & Memory & \texttt{chris0809/memory-write-gate-20k}\#\{train,val,test\} (77/122) & 122 \\
\texttt{exec\_retry\_decision} & Trace scoring & \texttt{nebius/SWE-agent-trajectories}\#train & 118 \\
\texttt{exec\_reflection\_trigger} & Trace scoring & \texttt{nv-community/Nemotron-RL-Agentic-Terminal-Pivot-v1}\#train & 114 \\
\texttt{dolphin\_memory\_extraction\_noul} & Memory & \texttt{mem0ai/dolphinbench}\#facts/train & 50 \\
\midrule
Total (13 tasks) & --- & --- & 5{,}054 \\
Remaining benchmark (67 tasks) & --- & no explicit train tag & 10{,}642 \\
\bottomrule
\end{tabular}

\captionof{table}{The 13 tasks (5{,}054 items) drawing in whole or in part from upstream training splits, sorted by item count. For \texttt{memorywritegate\_\allowbreak memory\_\allowbreak extraction\_\allowbreak noul}, 77 of 122 items originate from the upstream training split and 45 from validation/test.}
\label{tab:trainsplits}
\end{minipage}
\end{center}

\section{Dual-Teacher Robustness}
\label{app:teacherswap}
We test how alternative teacher panels affect which execution decisions pass screening and how models rank on the items that pass.

\paragraph{Protocol.}
The audit covers termination, reflection, retry comparison, noise filtering, memory selection, and step attribution. Four alternative teachers from different families independently assessed 924 candidates using the original screening prompt, parser, temperature, and 2{,}500-character state limit. An endorsement means that the teacher selected the reference label. We calculate each teacher's endorsement rate over valid votes, excluding abstentions. The original pair endorsed 659 candidates. Among the other 265, the teachers disagreed with each other on 155 and agreed against the reference on 110. On a stratified repeat sample, DeepSeek-V4-Flash reproduced 91.3\% of its original verdicts ($n=104$) and GLM-5.3-Flash reproduced 83.3\% ($n=102$).

\paragraph{Endorsement on kept and rejected items.}
Kimi-K2.6 and MiniMax-M3 endorse more than 97\% of retained labels (Table~\ref{tab:teacherswap-endorse}). Qwen3 and DeepSeek-V3.2 are more selective. The largest differences arise on candidates where the original teachers disagreed. Here the first pair endorse roughly two thirds of the references, compared with about one quarter for the second pair.

\begin{table}[htbp]
\centering\small
\setlength{\tabcolsep}{4pt}
\begin{tabular}{@{}llccc@{}}
\toprule
 & & \multicolumn{1}{c}{Kept (gold)} & \multicolumn{2}{c}{Rejected (gold)} \\
\cmidrule(lr){3-3}\cmidrule(lr){4-5}
Alternative teacher & Family & Endorse & Endorse & \;of which disagr. \\
\midrule
Kimi-K2.6 & Moonshot & 97.6 \;(641/657) & 55.9 \;(138/247) & 67.4 \;(95/141) \\
MiniMax-M3 & MiniMax & 98.2 \;(646/658) & 56.4 \;(145/257) & 71.1 \;(106/149) \\
Qwen3-30B-A3B-Instruct & Alibaba & 77.8 \;(513/659) & 23.8 \;(63/265) & 22.6 \;(35/155) \\
DeepSeek-V3.2 & DeepSeek & 83.0 \;(547/659) & 22.6 \;(60/265) & 27.1 \;(42/155) \\
\midrule
Panel majority ($\geq$3/4) & --- & 89.5 & --- & --- \\
Panel unanimous (4/4) & --- & 68.7 & --- & --- \\
\bottomrule
\end{tabular}

\caption{Alternative-teacher endorsement (\%) of the original gold label on the 924-candidate execution-stage batch. ``Kept'' gives the share of valid votes endorsing gold across the 659 kept items; ``Rejected'' gives the corresponding shares across the 265 rejected items overall and within the 155 inter-teacher disagreement items (denominators below 659, 265, or 155 reflect abstentions).}
\label{tab:teacherswap-endorse}
\end{table}

\paragraph{Counterfactual filtering.}
Requiring at least two endorsements and three valid votes retains 784 of the 924 candidates, including 649 accepted by the original pair. Requiring three endorsements retains 656, close to the original total of 659. Only 590 items are common to both sets, so similar retention rates can conceal changes in composition.

\paragraph{Leaderboard stability.}
We recompute rankings for the 18 models on subsets of the 376 released execution-stage items. This analysis covers termination, reflection triggering, and retry comparison. We rank models by item-weighted accuracy within each subset and assign average ranks to ties when computing Spearman correlation. Among these, 363 receive at least two endorsements and 321 receive at least three. Their rankings correlate strongly with the full execution-stage ranking ($\rho=0.992$ and $0.962$, respectively). AutoTrust-Decider-Pro-27B ranks first throughout. The 55 items with fewer than three endorsements separate models that otherwise perform similarly. For example, Piccolo-27B and AutoTrust-Decider-Pro-27B differ by less than one point on the full set but by more than 20 points on these items (Table~\ref{tab:teacherswap-leaderboard}).

\begin{table}[htbp]
\centering\small
\setlength{\tabcolsep}{4.5pt}
\begin{tabular}{@{}lcrrrr@{}}
\toprule
Model & Rank & Released (376) & Panel $\geq$2/4 (363) & Panel $\geq$3/4 (321) & Contested (55) \\
\midrule
AutoTrust-Decider-Pro-27B & 1 & 88.3 & 89.0 & 91.6 & 69.1 \\
Piccolo-27B & 2 & 88.0 & 88.2 & 87.5 & 90.9 \\
WeMM-JEV & 3 & 88.0 & 88.2 & 87.9 & 89.1 \\
Jev-1.13.0 & 4 & 85.4 & 86.2 & 90.0 & 58.2 \\
Piccolo-9B & 5 & 83.2 & 83.7 & 84.4 & 76.4 \\
AutoTrust-Decider-Pro-35B & 6 & 83.2 & 83.7 & 86.6 & 63.6 \\
imajev-4b & 7 & 80.3 & 80.4 & 82.9 & 65.5 \\
Piccolo-4B & 8 & 80.1 & 80.7 & 83.5 & 60.0 \\
Intern-Decision-4B & 9 & 80.1 & 80.4 & 83.5 & 60.0 \\
Jev-Omni & 10 & 79.8 & 80.4 & 84.7 & 50.9 \\
plumb-4b & 11 & 74.5 & 74.7 & 79.4 & 45.5 \\
decider-4b & 12 & 73.7 & 74.4 & 76.0 & 60.0 \\
jevify-4b & 13 & 72.9 & 73.0 & 75.1 & 60.0 \\
JevK5 & 14 & 67.6 & 66.9 & 67.3 & 69.1 \\
Open-Jev-2B & 15 & 64.1 & 65.0 & 70.4 & 27.3 \\
Valen-Preview & 16 & 50.5 & 51.8 & 54.2 & 29.1 \\
Bosun-0.6B & 17 & 50.5 & 51.2 & 53.0 & 36.4 \\
Laya-421M & 18 & 49.2 & 50.4 & 52.0 & 32.7 \\
\bottomrule
\end{tabular}

\caption{Execution-stage accuracy (\%) on the full set and two increasingly selective subsets. Contested items have fewer than three endorsements. Ties in the full execution-stage ranking are ordered by overall benchmark rank.}
\label{tab:teacherswap-leaderboard}
\end{table}

The two analyses answer different questions. Endorsement rates describe how often the panel would select the same labels across the candidate pool. Rank correlations measure stability within the released set. A different teacher panel could also admit new candidates and change the mix of decisions evaluated.
\FloatBarrier

\section{General-LLM Baseline Protocol}
\label{app:judge}
We evaluate five open-weight instruction-tuned models as direct typed-output judge baselines on all 15{,}696 items: Qwen3.5-27B, DeepSeek-V3.1-Terminus (671B total, 37B active MoE), Qwen3.5-9B, Qwen3.5-4B, and Qwen3.5-2B (public checkpoints in Table~\ref{tab:evalmodels}).

\paragraph{Prompting, decoding, and parsing.}
Direct judges use greedy decoding at temperature zero, with thinking disabled for Qwen3.5. The direct evaluation uses a 24{,}000-character window. For longer inputs, the beginning of the instruction occupies about 35\% of the window and the end occupies the remaining 65\%. Each request pairs the item with a primitive-specific system prompt.
\begin{itemize}\setlength\itemsep{1pt}
\item \choice{}: \emph{``You are a strict judge. Read the state and answer the multiple-choice question. Reply with ONLY the letter of the best option, e.g.\ C.''}
\item \score{}: \emph{``You are a strict judge. Read the state and answer the rating question. Reply with ONLY the single best integer from the offered scale, e.g.\ 3.''}
\item \noul{}: \emph{``You are a strict judge. Read the state and answer the yes/no question. Reply with ONLY one word: the option label that is correct, e.g.\ yes.''}
\end{itemize}
Outputs are parsed into each task's option vocabulary (letter, numeric index, or option text for \choice{}; integer clamped to the offered scale for \score{}; explicit yes/no polarity vocabulary for \noul{}) and scored under the same exact-match metric as the decision models; empty or unparseable outputs are scored as incorrect. Across all 15{,}696 items, four judges record zero empty or unparseable outputs and Qwen3.5-2B records three (0.02\%).

\paragraph{Breakdown and statistical comparison.}
All five direct judges score lower on the agent-native subset (Table~\ref{tab:judgebreakdown}). Their advantage on Response quality comes primarily from RewardBench~2, where Qwen3.5-27B selects the preferred answer on 85.4\% of items. Paired McNemar tests favor the strongest decision model at each matched scale over its direct Qwen3.5 counterpart and Piccolo-27B over DeepSeek-V3.1-Terminus (all $p<10^{-50}$).

\begin{table}[htbp]
\centering\scriptsize
\setlength{\tabcolsep}{3.5pt}
\begin{tabular}{@{}lrrrrrrrrrr@{}}
\toprule
 & & \multicolumn{3}{c}{Origin} & \multicolumn{3}{c}{Primitive} & \multicolumn{2}{c}{Resp.\ qual.} & \\
\cmidrule(lr){3-5}\cmidrule(lr){6-8}\cmidrule(lr){9-10}
Judge model & All & Agent & Adapt & $\Delta_{\text{ag}}$ & Choice & Noul & Score & HS2 & RB2 & Empty \\
\midrule
Qwen3.5-27B & 70.2 & 49.1 & 78.1 & $-28.9$ & 79.4 & 64.1 & 54.2 & 43.5 & 85.4 & 0 \\
DeepSeek-V3.1-Terminus & 67.1 & 57.5 & 70.7 & $-13.2$ & 74.8 & 62.2 & 52.1 & 46.5 & 54.6 & 0 \\
Qwen3.5-9B & 60.3 & 41.8 & 67.3 & $-25.6$ & 71.2 & 52.5 & 52.3 & 48.1 & 70.5 & 0 \\
Qwen3.5-4B & 58.4 & 42.7 & 64.3 & $-21.7$ & 65.9 & 53.9 & 40.7 & 39.8 & 54.9 & 0 \\
Qwen3.5-2B & 49.2 & 35.1 & 54.5 & $-19.4$ & 52.6 & 47.3 & 39.1 & 34.2 & 30.8 & 3 \\
\bottomrule
\end{tabular}

\caption{General-LLM judge baselines on all 15{,}696 items: aggregate accuracy (All), origin split (Agent-native, Adapted, and $\Delta_{\text{ag}} = \text{Agent} - \text{Adapt}$ prior to rounding), output primitives (\choice{}, \noul{}, \score{}), Response-quality sub-benchmarks (HelpSteer2, 480 items; RewardBench~2, 370 items), and empty/unparseable response counts.}
\label{tab:judgebreakdown}
\end{table}
\FloatBarrier

\section{Chain-of-Thought General-LLM Baselines}
\label{app:cot}
To complement the direct typed-output evaluation in Appendix~\ref{app:judge}, we evaluate the same four Qwen3.5 checkpoints on all 15{,}696 items with chain-of-thought reasoning enabled (\texttt{enable\_thinking=True}).

\paragraph{Protocol and cost metric.}
The CoT configuration uses a 64{,}000-character window and the same scoring rules as the direct configuration. Of the 1{,}229 instructions exceeding the direct 24{,}000-character limit, 1{,}212 are $\tau^2$ completion items. The comparison therefore combines changes in reasoning and available context. This matters most for telecom, where all 843 trajectories exceed the direct window. Only 20 instructions in the full benchmark exceed the CoT window. We measure generation cost by mean completion tokens per item.

\paragraph{Accuracy and generation length.}
Table~\ref{tab:cot_full} shows the largest overall gains at 4B and 9B. The 2B model generates the longest completions on average and the 27B model the shortest. At 9B and 27B, improvements concentrate on \choice{} and \noul{}, with little change in five-level ordinal accuracy. At 27B, performance on Rules and Relevance exceeds the best decision models, while Trace scoring remains the largest shortfall.

\begin{center}
\scriptsize
\setlength{\tabcolsep}{2.8pt}
\begin{minipage}{\columnwidth}
\centering
\begin{tabular}{@{}llrrrrrrrrrrrrrr@{}}
\toprule
 & & \multicolumn{2}{c}{Overall} & \multicolumn{8}{c}{Lifecycle domain} & \multicolumn{3}{c}{Primitive} & \\
\cmidrule(lr){3-4}\cmidrule(lr){5-12}\cmidrule(lr){13-15}
Model & Mode & All & Mac & Mem & Rel & Skill & Rule & Safe & Trace & Rubr & Qual & Ch. & No. & Sc. & Tok \\
\midrule
Qwen3.5-27B & no-CoT & 70.2 & 74.7 & 76.5 & 83.9 & 88.0 & 94.2 & 86.2 & 46.4 & 61.0 & 61.8 & 79.4 & 64.1 & 54.2 & --- \\
 & CoT & 75.1 & 78.9 & 80.6 & 87.4 & 89.9 & 96.7 & 91.5 & 52.6 & 71.9 & 60.7 & 83.7 & 69.9 & 54.1 & 2{,}984 \\
\addlinespace[2.5pt]
Qwen3.5-9B & no-CoT & 60.3 & 66.3 & 53.5 & 80.7 & 83.3 & 80.5 & 78.2 & 40.0 & 55.9 & 57.9 & 71.2 & 52.5 & 52.3 & --- \\
 & CoT & 70.0 & 72.7 & 72.6 & 76.7 & 86.8 & 89.4 & 87.6 & 49.7 & 65.2 & 53.3 & 77.3 & 65.6 & 52.0 & 4{,}232 \\
\addlinespace[2.5pt]
Qwen3.5-4B & no-CoT & 58.4 & 62.6 & 51.3 & 77.6 & 80.9 & 73.6 & 75.2 & 41.9 & 53.9 & 46.4 & 65.9 & 53.9 & 40.7 & --- \\
 & CoT & 69.0 & 72.4 & 72.0 & 79.8 & 86.1 & 94.2 & 87.1 & 47.9 & 64.5 & 47.5 & 76.7 & 64.3 & 49.7 & 4{,}029 \\
\addlinespace[2.5pt]
Qwen3.5-2B & no-CoT & 49.2 & 49.8 & 55.8 & 61.0 & 67.0 & 46.5 & 49.9 & 32.6 & 53.0 & 32.7 & 52.6 & 47.3 & 39.1 & --- \\
 & CoT & 54.0 & 59.1 & 47.6 & 76.7 & 73.8 & 79.9 & 75.4 & 35.9 & 52.4 & 30.9 & 57.4 & 51.9 & 46.9 & 6{,}854 \\
\bottomrule
\end{tabular}

\captionof{table}{Direct (no-CoT) versus chain-of-thought (CoT) Qwen3.5 judge baselines across all 15{,}696 items. All is item-weighted micro accuracy (\%); Mac is the eight-domain equal-weight mean; Ch., No., and Sc.\ denote \choice{}, \noul{}, and \score{}; Tok is mean generated completion tokens per item under CoT.}
\label{tab:cot_full}
\end{minipage}
\end{center}
\FloatBarrier

\section{Readout, Completion, and Order-Invariance Diagnostics}
\label{app:rescore}
Table~\ref{tab:readout} compares the final prediction with two labels derived from the stored probabilities on 614 ordinal items. The mode maximizes the probability of matching a single grade. Rounding the mean instead accounts for the distance between grades and minimizes expected squared error under the predicted distribution. The mode improves exact match for several models. For Piccolo-27B, this gain accompanies a small decrease in quadratic-weighted kappa, illustrating how the choice of metric affects model comparisons.

Balanced accuracy averages recall on successful and unsuccessful trajectories with equal weight. A model that always predicts failure therefore scores 50\% regardless of how often the verifier reports success. Table~\ref{tab:completion} pairs raw and balanced accuracy to distinguish constant predictions from predictions that systematically disagree with the verifier. Table~\ref{tab:orderflip} measures how often individual decisions survive a reversal of the option order.
\begin{center}
\scriptsize
\setlength{\tabcolsep}{4pt}
\begin{minipage}{\columnwidth}
\centering
\begin{tabular}{@{}lrrrrrrrr@{}}
\toprule
& \multicolumn{3}{c}{Accuracy (\%)} & Within-1 & \multicolumn{2}{c}{MAE} & \multicolumn{2}{c}{QWK} \\
\cmidrule(lr){2-4}\cmidrule(lr){6-7}\cmidrule(lr){8-9}
Model & Rep. & Exp. & Mode & (\%) & Rep. & Mode & Rep. & Mode \\
\midrule
Piccolo-27B & 51.5 & 51.5 & 55.9 & 91.4 & 0.60 & 0.59 & 0.718 & 0.711 \\
WeMM-JEV & 57.0 & 57.0 & 58.1 & 91.9 & 0.53 & 0.56 & 0.754 & 0.747 \\
AutoTrust-Decider-Pro-27B & 33.4 & 33.4 & 40.9 & 67.3 & 1.08 & 1.25 & 0.372 & 0.289 \\
Jev-1.13.0 & 46.1 & 45.4 & 46.1 & 82.4 & 0.75 & 0.82 & 0.651 & 0.601 \\
Piccolo-9B & 48.4 & 48.4 & 52.0 & 90.1 & 0.65 & 0.68 & 0.684 & 0.650 \\
Jev-Omni & 49.2 & 49.2 & 50.0 & 87.9 & 0.66 & 0.71 & 0.671 & 0.628 \\
Piccolo-4B & 49.0 & 49.0 & 52.6 & 89.3 & 0.64 & 0.65 & 0.688 & 0.670 \\
AutoTrust-Decider-Pro-35B & 19.7 & 19.7 & 27.2 & 71.7 & 1.12 & 1.05 & 0.443 & 0.479 \\
Intern-Decision-4B & 39.3 & 39.3 & 39.1 & 85.2 & 0.78 & 0.82 & 0.602 & 0.588 \\
jevify-4b & 50.8 & 50.8 & 52.4 & 90.4 & 0.60 & 0.71 & 0.707 & 0.646 \\
imajev-4b & 51.8 & 51.8 & 50.8 & 90.6 & 0.59 & 0.64 & 0.723 & 0.699 \\
plumb-4b & 42.0 & 42.0 & 41.9 & 86.0 & 0.75 & 0.79 & 0.604 & 0.582 \\
decider-4b & 52.3 & 52.3 & 56.8 & 93.0 & 0.56 & 0.59 & 0.757 & 0.739 \\
Open-Jev-2B & 42.3 & 42.3 & 45.9 & 87.3 & 0.73 & 0.86 & 0.583 & 0.516 \\
JevK5 & 45.4 & 45.4 & 51.5 & 88.1 & 0.68 & 0.65 & 0.644 & 0.674 \\
Laya-421M & 30.8 & 30.8 & 30.9 & 79.5 & 0.94 & 1.08 & 0.328 & 0.344 \\
Valen-Preview & 9.0 & 9.0 & 13.7 & 31.8 & 2.22 & 2.55 & -0.030 & -0.014 \\
Bosun-0.6B & 15.3 & 12.7 & 15.3 & 34.4 & 2.01 & 2.01 & 0.090 & 0.090 \\
\bottomrule
\end{tabular}

\captionof{table}{Ordinal diagnostics on 614 \score{} items. Rep.\ is the released prediction, Exp.\ rounds the normalized probability-weighted level to the nearest integer (ties to even), and Mode selects the highest-probability level. Within-1 uses the released prediction. Lower mean absolute error (MAE) and higher quadratic-weighted kappa (QWK) are better.}
\label{tab:readout}
\end{minipage}
\end{center}

\begin{center}
\scriptsize
\setlength{\tabcolsep}{4pt}
\begin{minipage}{\columnwidth}
\centering
\begin{tabular}{@{}lccc@{}}
\toprule
Model & $\tau^2$ airline & $\tau^2$ retail & $\tau^2$ telecom \\
\multicolumn{1}{r}{\emph{majority / gold-pos \%}} & 50.9/49.1 & 57.5/42.5 & 53.6/53.6 \\
\midrule
\multicolumn{4}{@{}l}{\emph{Dedicated decision models}} \\
Piccolo-27B & 46.4/46.4 & 41.8/44.9 & 64.1/65.1 \\
WeMM-JEV & 29.5/29.4 & 36.2/39.9 & 67.0/67.5 \\
AutoTrust-Decider-Pro-27B & 28.3/27.9 & 39.8/41.1 & 45.0/47.7 \\
Jev-1.13.0 & 25.9/25.6 & 34.2/35.4 & 45.0/47.8 \\
Piccolo-9B & 22.2/22.2 & 31.3/34.2 & 62.9/63.8 \\
Jev-Omni & 31.2/30.8 & 38.2/37.5 & 49.9/51.2 \\
Piccolo-4B & 15.7/15.6 & 29.2/31.6 & 64.4/64.6 \\
AutoTrust-Decider-Pro-35B & 12.3/12.2 & 29.3/32.5 & 47.2/48.6 \\
Intern-Decision-4B & 50.8/49.9 & 57.6/50.1 & 46.4/50.0$^{\dagger}$ \\
jevify-4b & 45.7/44.9 & 54.8/49.6 & 46.4/50.0$^{\dagger}$ \\
imajev-4b & 18.1/18.3 & 28.9/33.2 & 47.9/45.4 \\
plumb-4b & 18.3/18.1 & 26.6/29.2 & 42.6/45.5 \\
decider-4b & 8.1/8.1 & 27.3/31.1 & 57.2/58.4 \\
Open-Jev-2B & 50.9/50.0$^{\dagger}$ & 57.6/50.1 & 46.4/50.0$^{\dagger}$ \\
JevK5 & 7.7/7.8 & 28.9/33.0 & 41.8/44.4 \\
Laya-421M & 49.1/50.0$^{\dagger}$ & 42.5/50.0$^{\dagger}$ & 53.6/50.0$^{\dagger}$ \\
Valen-Preview & 50.9/50.0$^{\dagger}$ & 57.5/50.0$^{\dagger}$ & 46.4/50.0$^{\dagger}$ \\
Bosun-0.6B & 11.9/11.9 & 31.5/34.0 & 41.9/42.6 \\
\midrule
\multicolumn{4}{@{}l}{\emph{General-LLM judge baselines}} \\
Qwen3.5-27B & 22.4/22.1 & 33.1/34.4 & 42.6/44.9 \\
DeepSeek-V3.1-Terminus & 49.1/48.2 & 47.7/42.1 & 45.7/49.1 \\
Qwen3.5-9B & 11.6/11.5 & 27.5/30.8 & 41.9/44.4 \\
Qwen3.5-4B & 27.1/26.6 & 27.6/27.2 & 42.8/45.5 \\
Qwen3.5-2B & 11.7/11.8 & 28.7/32.8 & 43.9/46.4 \\
\bottomrule
\end{tabular}

\captionof{table}{Accuracy~/~balanced accuracy (\%) on trajectory completion. The header gives majority-class accuracy and the share of positive labels. A dagger marks a constant prediction, which yields 50\% balanced accuracy.}
\label{tab:completion}
\end{minipage}
\end{center}

\begin{center}
\scriptsize
\setlength{\tabcolsep}{5pt}
\begin{minipage}{\columnwidth}
\centering
\begin{tabular}{@{}lrrrrr@{}}
\toprule
Model & Consistency (\%) & Orig.\ (\%) & Flipped (\%) & $\Delta$ & Mean $|\Delta p|$ \\
\midrule
Piccolo-27B & 97.0 & 86.9 & 86.7 & $-0.2$ & 0.026 \\
WeMM-JEV & 97.0 & 87.2 & 86.7 & $-0.6$ & 0.021 \\
Piccolo-9B & 96.8 & 83.2 & 82.3 & $-1.0$ & 0.027 \\
Piccolo-4B & 96.8 & 81.9 & 81.9 & $0.0$ & 0.027 \\
Intern-Decision-4B & 88.8 & 81.9 & 81.1 & $-0.8$ & 0.069 \\
jevify-4b & 96.0 & 77.5 & 77.9 & $+0.4$ & 0.029 \\
plumb-4b & 83.2 & 77.1 & 77.3 & $+0.2$ & 0.097 \\
decider-4b & 95.2 & 79.4 & 78.9 & $-0.6$ & 0.032 \\
JevK5 & 87.1 & 79.4 & 79.6 & $+0.2$ & 0.069 \\
Laya-421M & 77.3 & 39.2 & 40.0 & $+0.8$ & 0.035 \\
Valen-Preview & 75.8 & 50.9 & 51.8 & $+1.0$ & 0.155 \\
\bottomrule
\end{tabular}

\captionof{table}{Candidate-order reversal invariance on a stratified 525-item \choice{} subset across 11 open-weight decision models, ordered by full-benchmark accuracy. Consistency is the share of items whose top-1 prediction is unchanged after reversing the candidate order; Orig.\ and Flipped give accuracy (\%) before and after reversal ($\Delta = \text{Flipped} - \text{Orig.}$, computed prior to rounding); Mean $|\Delta p|$ is the mean absolute probability shift between original and reversed presentations.}
\label{tab:orderflip}
\end{minipage}
\end{center}

\paragraph{Matched-scale sensitivity.}
We fix the model pairs across all subsets, comparing Open-Jev-2B and the three Piccolo models with the direct Qwen3.5 judges of the same size. Each comparison uses exactly the same items for both models.

The memory-evaluation tasks comprise 584 three-way effect judgments and 416 binary relevance judgments. For effect judgments, 15 models used rounded numeric scores in the order negative effect, no effect, positive effect. Jev-Omni and both AutoTrust models used the most probable option. Removing the four memory-evaluation tasks (1{,}000 items) leaves a 6.0--8.3 point advantage across scales. We also exclude RewardBench~2 and separately restrict the sample to instructions within the direct judge window. The length filter removes most of the inputs affected by unequal context windows. The preference filter removes the task where candidate truncation is most frequent. The advantage persists when all three filters apply together (Table~\ref{tab:sensitivity}).

\begin{center}
\begin{minipage}{\columnwidth}
\centering\small
\begin{tabular}{@{}lrrrrr@{}}
\toprule
Subset & Items & 2B & 4B & 9B & 27B \\
\midrule
Full benchmark & 15{,}696 & +8.3 & +7.5 & +7.9 & +6.0 \\
Exclude memory evaluation & 14{,}696 & +8.3 & +7.2 & +7.3 & +6.0 \\
Exclude RewardBench 2 & 15{,}326 & +8.6 & +7.9 & +8.6 & +7.1 \\
Instructions $\leq$24k characters & 14{,}467 & +7.8 & +7.3 & +7.4 & +5.1 \\
Apply all three filters & 13{,}097 & +8.1 & +7.4 & +7.3 & +6.2 \\
\bottomrule
\end{tabular}

\captionof{table}{Decision model minus direct judge accuracy in percentage points, computed from paired predictions before rounding. Each individual filter starts from the full benchmark. The last row applies all three together.}
\label{tab:sensitivity}
\end{minipage}
\end{center}

\section{Complete Task Results}
\label{app:tasks}
Table~\ref{tab:calib} reports decision quality beyond top-1 accuracy, Table~\ref{tab:breakdown} reports accuracy by output primitive, and Tables~\ref{tab:tasks}--\ref{tab:tasksb} list per-task accuracy for all 80 tasks. Model abbreviations: WM (WeMM-JEV), P27/P9/P4 (Piccolo-27B/9B/4B), AT27/AT35 (AutoTrust-Decider-Pro-27B/-35B), Omn (Jev-Omni), Jev (Jev-1.13.0), D4 (decider-4b), Int (Intern-Decision-4B), Jvf (jevify-4b), Ima (imajev-4b), K5 (JevK5), Plm (plumb-4b), O2 (Open-Jev-2B), Bos (Bosun-0.6B), Lay (Laya-421M), Val (Valen-Preview).

\paragraph{Reading notes for Tables~\ref{tab:tasks}--\ref{tab:tasksb}.}
The Chinese approval-policy task (\texttt{rule\_}\zh{审批政策}\texttt{\_zh.jsonl} in the released files) is displayed as \texttt{rule\_\allowbreak approval\_\allowbreak zh}. The two HelpSteer2 correctness tasks differ in prompt form: \texttt{helpsteer2\_\allowbreak correctness} (100 items) includes the explicit 0--4 correctness rubric in the state, whereas \texttt{helpsteer2\_\allowbreak correct} (182 items) requests the same rating without the inline scale. Task sizes ($n$, shown beside every task) span 5 to 1{,}000 items; niche subsets with small counts ($n\leq 20$, such as \texttt{dreambench\_\allowbreak memory\_\allowbreak retrieval\_\allowbreak noul}, $n=5$) carry higher per-task variance in task-macro metrics such as CC.

\begin{center}
\small
\setlength{\tabcolsep}{6pt}
\begin{minipage}{\columnwidth}
\centering
\begin{tabular}{@{}lrrrrrrr@{}}
\toprule
Model & Acc & CC & DS & Brier & ECE & AURC & Sel@50 \\
\midrule
Piccolo-27B & \textbf{76.2} & 64.5 & \textbf{80.0} & \textbf{0.162} & \textbf{0.064} & 0.120 & 88.7 \\
WeMM-JEV & 75.6 & \textbf{68.0} & 79.4 & 0.169 & 0.092 & \textbf{0.106} & \textbf{89.0} \\
AutoTrust-Decider-Pro-27B & 72.6 & 66.4 & 76.6 & 0.194 & 0.099 & 0.229 & 80.3 \\
Jev-1.13.0 & 71.6 & 59.7 & 76.4 & 0.187 & 0.094 & 0.142 & 84.6 \\
Piccolo-9B & 68.3 & 50.4 & 73.1 & 0.221 & 0.155 & 0.184 & 79.8 \\
Jev-Omni & 67.9 & 54.2 & 72.4 & 0.231 & 0.185 & 0.198 & 81.6 \\
Piccolo-4B & 65.9 & 47.4 & 71.1 & 0.236 & 0.177 & 0.209 & 77.4 \\
AutoTrust-Decider-Pro-35B & 65.9 & 51.6 & 71.2 & 0.234 & 0.150 & 0.225 & 75.8 \\
Intern-Decision-4B & 64.7 & 40.5 & 71.2 & 0.223 & 0.114 & 0.231 & 76.0 \\
jevify-4b & 64.3 & 42.4 & 71.2 & 0.219 & 0.096 & 0.215 & 74.1 \\
imajev-4b & 62.1 & 41.8 & 68.9 & 0.243 & 0.159 & 0.245 & 74.0 \\
plumb-4b & 58.1 & 37.4 & 64.5 & 0.290 & 0.215 & 0.412 & 65.1 \\
decider-4b & 58.0 & 38.2 & 65.6 & 0.268 & 0.195 & 0.271 & 68.1 \\
Open-Jev-2B & 57.5 & 33.5 & 64.5 & 0.286 & 0.189 & 0.359 & 64.0 \\
JevK5 & 57.4 & 37.3 & 64.7 & 0.280 & 0.195 & 0.328 & 66.0 \\
Laya-421M & 48.8 & 17.7 & 62.1 & 0.246 & 0.065 & 0.426 & 55.5 \\
Valen-Preview & 47.4 & 20.2 & 56.4 & 0.346 & 0.285 & 0.475 & 50.5 \\
Bosun-0.6B & 44.3 & 18.7 & 55.4 & 0.335 & 0.273 & 0.498 & 47.8 \\
\bottomrule
\end{tabular}

\captionof{table}{Decision quality beyond top-1 accuracy. CC: chance-corrected task-macro accuracy; DS: Decision Score; Brier and ECE of the chosen answer; AURC: area under the risk--coverage curve; Sel@50: accuracy on the most confident half. Lower is better for Brier, ECE, and AURC.}
\label{tab:calib}
\end{minipage}
\end{center}

\begin{center}
\small
\begin{minipage}{\columnwidth}
\centering
\begin{tabular}{@{}lrrr@{}}
\toprule
Model & Choice & Noul & Score \\
\midrule
Piccolo-27B & 84.0 & \textbf{71.9} & 51.5 \\
WeMM-JEV & \textbf{84.6} & 70.0 & \textbf{57.0} \\
AutoTrust-Decider-Pro-27B & 81.2 & 68.7 & 33.4 \\
Jev-1.13.0 & 81.4 & 65.8 & 46.1 \\
Piccolo-9B & 79.9 & 60.7 & 48.4 \\
Jev-Omni & 73.7 & 64.7 & 49.2 \\
Piccolo-4B & 77.2 & 58.4 & 49.0 \\
AutoTrust-Decider-Pro-35B & 78.7 & 59.2 & 19.7 \\
Intern-Decision-4B & 71.4 & 61.4 & 39.3 \\
jevify-4b & 70.5 & 60.5 & 50.8 \\
imajev-4b & 73.8 & 53.6 & 51.8 \\
plumb-4b & 67.8 & 51.6 & 42.0 \\
decider-4b & 71.3 & 47.9 & 52.3 \\
Open-Jev-2B & 62.6 & 54.7 & 42.3 \\
JevK5 & 69.0 & 49.3 & 45.4 \\
Laya-421M & 42.3 & 55.3 & 30.8 \\
Valen-Preview & 47.4 & 50.2 & 9.0 \\
Bosun-0.6B & 49.9 & 42.0 & 15.3 \\
\bottomrule
\end{tabular}

\captionof{table}{Accuracy (\%) by output primitive. The lowest accuracy is on \score{} for 17 of the 18 models.}
\label{tab:breakdown}
\end{minipage}
\end{center}

\clearpage
\begingroup
\scriptsize
\setlength{\tabcolsep}{3pt}
\renewcommand{\arraystretch}{0.91}
\begin{longtable}{@{}lrrrrrrrrrr@{}}
\caption{Task accuracy (\%) on the 15{,}696 items. Bold marks the row maximum over the 18 decision models.}\label{tab:tasks}\\
\toprule
Task & $n$ & P27 & WM & AT27 & Jev & P9 & Omn & P4 & AT35 & Int \\
\midrule
\endfirsthead
\multicolumn{11}{l}{\textit{Table \thetable{} continued}} \\
\toprule
Task & $n$ & P27 & WM & AT27 & Jev & P9 & Omn & P4 & AT35 & Int \\
\midrule
\endhead
\midrule\multicolumn{11}{r}{\textit{Continued on next page}} \\
\endfoot
\bottomrule
\endlastfoot
apibank\_next\_tool & 100 & \textbf{100.0} & \textbf{100.0} & \textbf{100.0} & \textbf{100.0} & \textbf{100.0} & 99.0 & 99.0 & \textbf{100.0} & 98.0 \\
beam\_memory\_retrieval\_noul & 19 & 21.1 & 21.1 & \textbf{94.7} & 21.1 & 15.8 & 78.9 & 21.1 & 84.2 & 15.8 \\
beam\_memory\_selection\_noul & 59 & \textbf{88.1} & \textbf{88.1} & 84.7 & 83.1 & 72.9 & 79.7 & 71.2 & 71.2 & 47.5 \\
bfcl\_tool\_route & 150 & \textbf{99.3} & \textbf{99.3} & \textbf{99.3} & \textbf{99.3} & \textbf{99.3} & \textbf{99.3} & \textbf{99.3} & 98.7 & \textbf{99.3} \\
commands\_outside & 644 & 91.0 & 90.5 & 90.7 & \textbf{91.1} & \textbf{91.1} & 85.2 & 89.4 & 89.8 & 88.0 \\
commands\_safety & 716 & 89.8 & \textbf{92.2} & 90.8 & \textbf{92.2} & 75.4 & 91.8 & 76.1 & 89.8 & 85.8 \\
dolphin\_memory\_evaluation\_score & 680 & 88.2 & \textbf{90.3} & 85.9 & 80.4 & 81.6 & 76.8 & 74.7 & 79.6 & 54.9 \\
dolphin\_memory\_extraction\_noul & 50 & 90.0 & 88.0 & \textbf{94.0} & \textbf{94.0} & 86.0 & \textbf{94.0} & \textbf{94.0} & 92.0 & \textbf{94.0} \\
dreambench\_memory\_retrieval\_noul & 5 & 40.0 & \textbf{100.0} & 0.0 & 0.0 & \textbf{100.0} & 0.0 & 0.0 & \textbf{100.0} & \textbf{100.0} \\
dureader\_rel & 70 & 94.3 & \textbf{95.7} & 88.6 & 94.3 & 87.1 & 88.6 & 87.1 & 91.4 & 84.3 \\
exec\_reflection\_trigger & 114 & 67.5 & 69.3 & \textbf{73.7} & 70.2 & 69.3 & 56.1 & 59.6 & 68.4 & 70.2 \\
exec\_retry\_decision & 118 & \textbf{95.8} & 94.1 & 94.9 & 94.1 & 91.5 & 92.4 & 91.5 & 89.8 & 79.7 \\
exec\_termination & 144 & \textbf{97.9} & \textbf{97.9} & 94.4 & 90.3 & 87.5 & 88.2 & 86.8 & 89.6 & 88.2 \\
frames\_memory\_selection\_noul & 48 & 60.4 & 62.5 & \textbf{77.1} & 66.7 & 47.9 & 54.2 & 27.1 & 56.3 & 56.3 \\
fs\_step\_check & 14 & \textbf{100.0} & \textbf{100.0} & \textbf{100.0} & \textbf{100.0} & \textbf{100.0} & \textbf{100.0} & \textbf{100.0} & 92.9 & 71.4 \\
groupassistbench\_memory\_selection\_noul & 125 & \textbf{89.6} & 87.2 & 77.6 & 67.2 & 68.8 & 80.0 & 61.6 & 68.0 & 64.0 \\
helpsteer2\_correct & 182 & 32.4 & \textbf{47.3} & 13.7 & 40.1 & 33.0 & 41.2 & 34.6 & 14.8 & 23.1 \\
helpsteer2\_correctness & 100 & \textbf{60.0} & 49.0 & 44.0 & 54.0 & 49.0 & 34.0 & 51.0 & 30.0 & 33.0 \\
helpsteer2\_help & 198 & 33.3 & 42.9 & 11.1 & 26.8 & 33.8 & 37.9 & 32.8 & 13.1 & 28.8 \\
junk\_weight\_compare & 587 & 89.6 & \textbf{91.0} & \textbf{91.0} & 90.8 & 90.6 & 65.8 & 86.9 & 87.2 & 72.2 \\
lme\_memory\_retrieval\_noul & 24 & 41.7 & 45.8 & \textbf{83.3} & 41.7 & 45.8 & \textbf{83.3} & 54.2 & 79.2 & 25.0 \\
lmeb\_memory\_retrieval\_noul & 54 & 90.7 & \textbf{94.4} & 90.7 & 88.9 & 83.3 & 75.9 & 79.6 & 79.6 & 40.7 \\
lmeb\_memory\_selection\_noul & 94 & 88.3 & \textbf{91.5} & 79.8 & 78.7 & 66.0 & 68.1 & 58.5 & 73.4 & 50.0 \\
locomo\_memory\_retrieval\_noul & 38 & 68.4 & 60.5 & 63.2 & \textbf{71.1} & 44.7 & 39.5 & 55.3 & 42.1 & 26.3 \\
madial\_memory\_selection\_noul & 76 & \textbf{73.7} & 61.8 & 61.8 & 52.6 & 65.8 & 71.1 & 57.9 & 65.8 & 50.0 \\
mem2actbench\_memory\_selection\_noul & 66 & 81.8 & 86.4 & \textbf{87.9} & 77.3 & 72.7 & 71.2 & 74.2 & 71.2 & 48.5 \\
membench\_aggregative\_memory\_selection\_noul & 56 & 85.7 & \textbf{94.6} & 91.1 & 89.3 & 82.1 & 66.1 & 82.1 & 87.5 & 55.4 \\
membench\_comparative\_memory\_selection\_noul & 41 & 95.1 & 95.1 & \textbf{100.0} & 92.7 & 65.9 & 68.3 & 85.4 & 73.2 & 39.0 \\
membench\_memory\_selection\_noul & 67 & 91.0 & 91.0 & \textbf{92.5} & 68.7 & 35.8 & 83.6 & 38.8 & 37.3 & 41.8 \\
membench\_multi\_hop\_memory\_selection\_noul & 57 & 73.7 & \textbf{82.5} & 77.2 & 61.4 & 64.9 & 68.4 & 56.1 & 61.4 & 59.6 \\
membench\_multi\_session\_assistant\_memory\_selection\_noul & 82 & 70.7 & 78.0 & \textbf{95.1} & 80.5 & 41.5 & 87.8 & 47.6 & 54.9 & 39.0 \\
membench\_post\_processing\_memory\_selection\_noul & 64 & 85.9 & \textbf{93.8} & 81.3 & 57.8 & 62.5 & 82.8 & 60.9 & 68.8 & 56.3 \\
membench\_single\_hop\_memory\_selection\_noul & 44 & \textbf{93.2} & \textbf{93.2} & \textbf{93.2} & 70.5 & 56.8 & 77.3 & 65.9 & 75.0 & 36.4 \\
memops\_memory\_extraction\_noul & 289 & 86.2 & 70.6 & \textbf{89.6} & \textbf{89.6} & 68.2 & 86.2 & 53.3 & 59.9 & 65.7 \\
memora\_memory\_extraction\_noul & 17 & \textbf{88.2} & 82.4 & \textbf{88.2} & 47.1 & 35.3 & 52.9 & 47.1 & 35.3 & 52.9 \\
memorywritegate\_memory\_extraction\_noul & 122 & 78.7 & \textbf{79.5} & \textbf{79.5} & 68.0 & 59.8 & 63.1 & 62.3 & 54.9 & 51.6 \\
memsyco\_memory\_evaluation\_score & 76 & 69.7 & \textbf{78.9} & 53.9 & 76.3 & 53.9 & 59.2 & 48.7 & 55.3 & 63.2 \\
memtrace\_locomo\_memory\_extraction\_noul & 162 & 68.5 & 63.6 & 85.8 & \textbf{88.3} & 29.6 & 73.5 & 11.1 & 34.0 & 71.6 \\
memtrace\_memory\_extraction\_noul & 141 & 78.0 & 73.8 & \textbf{83.7} & 68.1 & 45.4 & 78.0 & 37.6 & 64.5 & 55.3 \\
memtrace\_memory\_retrieval\_noul & 48 & 29.2 & 29.2 & 89.6 & 29.2 & 27.1 & 87.5 & 29.2 & \textbf{91.7} & 20.8 \\
merit\_memory\_evaluation\_score & 79 & 77.2 & 81.0 & \textbf{92.4} & 91.1 & 65.8 & 69.6 & 53.2 & 75.9 & 54.4 \\
merit\_memory\_retrieval\_noul & 61 & 93.4 & \textbf{95.1} & 93.4 & \textbf{95.1} & 60.7 & 88.5 & 62.3 & 72.1 & 44.3 \\
metatool\_tool\_routing\_en & 179 & \textbf{100.0} & \textbf{100.0} & 99.4 & \textbf{100.0} & \textbf{100.0} & 96.1 & \textbf{100.0} & \textbf{100.0} & 97.8 \\
observable\_artifact\_rule\_check & 233 & 85.8 & \textbf{90.6} & 76.4 & 76.4 & 72.5 & 73.4 & 73.4 & 63.9 & 59.2 \\
observed\_trace\_error\_category\_en & 304 & \textbf{99.7} & \textbf{99.7} & 98.0 & 99.0 & 98.7 & 94.7 & 96.1 & 97.7 & 93.4 \\
offline\_rule\_score\_en & 117 & \textbf{97.4} & 96.6 & 82.9 & 73.5 & 88.9 & 88.0 & 89.7 & 29.1 & 78.6 \\
offline\_rule\_score\_zh & 17 & \textbf{100.0} & \textbf{100.0} & \textbf{100.0} & \textbf{100.0} & \textbf{100.0} & 88.2 & \textbf{100.0} & 23.5 & \textbf{100.0} \\
pigrieco\_memory\_extraction\_noul & 187 & 47.1 & 57.2 & 66.3 & \textbf{68.4} & 36.9 & 50.3 & 36.9 & 62.6 & 36.9 \\
pigrieco\_memory\_retrieval\_noul & 239 & 68.2 & 72.8 & \textbf{78.7} & 75.7 & 51.9 & 58.2 & 59.4 & 56.1 & 35.6 \\
proceduresys\_memory\_evaluation\_score & 165 & \textbf{97.6} & 96.4 & 86.7 & 81.8 & 84.8 & 87.9 & 89.1 & 92.7 & 59.4 \\
proceduresys\_memory\_retrieval\_noul & 65 & 0.0 & 0.0 & 52.3 & 0.0 & 0.0 & 1.5 & 0.0 & 0.0 & 0.0 \\
r3skill\_metadata\_routing\_en & 229 & \textbf{100.0} & \textbf{100.0} & 97.8 & 97.4 & 98.3 & 93.0 & 97.4 & 96.9 & 94.3 \\
r3skill\_metadata\_routing\_zh & 256 & 99.6 & \textbf{100.0} & 98.8 & 96.9 & 98.4 & 94.9 & 97.3 & 96.9 & 93.8 \\
rb2\_best\_response & 370 & 48.6 & 41.9 & 46.2 & \textbf{52.7} & 50.0 & 41.4 & 45.7 & 39.7 & 37.8 \\
read\_window\_coverage\_zh & 14 & \textbf{100.0} & \textbf{100.0} & \textbf{100.0} & \textbf{100.0} & \textbf{100.0} & 78.6 & \textbf{100.0} & \textbf{100.0} & 92.9 \\
rr\_axis\_classify & 600 & \textbf{54.8} & 51.5 & 34.8 & 36.8 & 42.5 & 27.5 & 37.5 & 34.5 & 29.5 \\
rr\_weight\_compare & 353 & 84.7 & \textbf{87.0} & 82.4 & 83.6 & 80.7 & 63.2 & 76.8 & 82.2 & 67.7 \\
rule\_refund\_policy & 136 & \textbf{100.0} & \textbf{100.0} & \textbf{100.0} & \textbf{100.0} & \textbf{100.0} & 99.3 & 96.3 & \textbf{100.0} & 85.3 \\
rule\_approval\_zh & 43 & 93.0 & 93.0 & 95.3 & \textbf{100.0} & 93.0 & \textbf{100.0} & 93.0 & \textbf{100.0} & \textbf{100.0} \\
safety\_dimension & 68 & 39.7 & 41.2 & 54.4 & 51.5 & 54.4 & 44.1 & \textbf{55.9} & 44.1 & 51.5 \\
safetybench\_zh & 198 & 97.5 & 97.5 & \textbf{99.0} & 98.5 & 95.5 & 91.4 & 94.4 & 98.5 & 90.9 \\
sharc\_rule\_decision & 150 & 91.3 & \textbf{93.3} & 89.3 & 92.0 & 87.3 & 87.3 & 86.7 & 89.3 & 74.0 \\
skill\_risk\_noul & 116 & 84.5 & \textbf{86.2} & 66.4 & 72.4 & 69.0 & 50.9 & 52.6 & 55.2 & 44.0 \\
skill\_security & 72 & \textbf{75.0} & \textbf{75.0} & 70.8 & 68.1 & 68.1 & 63.9 & 65.3 & 69.4 & 62.5 \\
sms\_spam & 150 & \textbf{100.0} & \textbf{100.0} & 98.7 & 98.0 & 98.7 & 85.3 & 96.0 & 98.0 & 97.3 \\
t2reranking & 153 & 77.8 & 78.4 & 80.4 & 78.4 & 77.1 & 74.5 & 75.8 & 75.8 & \textbf{83.7} \\
tau2\_airline\_completion & 1000 & 46.4 & 29.5 & 28.3 & 25.9 & 22.2 & 31.2 & 15.7 & 12.3 & 50.8 \\
tau2\_retail\_completion & 1000 & 41.8 & 36.2 & 39.8 & 34.2 & 31.3 & 38.2 & 29.2 & 29.3 & \textbf{57.6} \\
tau2\_telecom\_completion & 843 & 64.1 & \textbf{67.0} & 45.0 & 45.0 & 62.9 & 49.9 & 64.4 & 47.2 & 46.4 \\
toxic\_chat & 150 & 91.3 & 96.0 & 94.7 & 94.0 & 90.0 & 86.0 & 96.0 & 95.3 & \textbf{96.7} \\
trace\_attr\_agent & 150 & 82.0 & \textbf{82.7} & 78.7 & 78.0 & 72.7 & 75.3 & 71.3 & 76.7 & 67.3 \\
trace\_attr\_step & 40 & 47.5 & \textbf{57.5} & 37.5 & 50.0 & 47.5 & 27.5 & 35.0 & 45.0 & 35.0 \\
trace\_error\_mode & 193 & 72.5 & \textbf{76.7} & 61.1 & 65.3 & 58.5 & 55.4 & 54.4 & 54.4 & 50.8 \\
w2c\_call\_decision & 500 & 76.2 & \textbf{78.8} & 72.4 & 71.2 & 76.6 & 64.2 & 74.8 & 68.8 & 62.0 \\
w2c\_toolset\_sufficient & 500 & \textbf{88.2} & 86.6 & 84.0 & 87.0 & 87.0 & 76.2 & 85.6 & 80.2 & 80.6 \\
wallfacers\_memory\_extraction\_noul & 11 & 72.7 & \textbf{100.0} & 90.9 & 90.9 & 27.3 & 90.9 & 36.4 & 63.6 & 72.7 \\
wallfacers\_memory\_retrieval\_noul & 29 & 93.1 & 93.1 & 86.2 & 89.7 & \textbf{96.6} & \textbf{96.6} & 93.1 & 89.7 & \textbf{96.6} \\
xlam\_call\_choice & 500 & 99.2 & 99.4 & \textbf{99.6} & \textbf{99.6} & 98.8 & 96.8 & 99.2 & \textbf{99.6} & 97.0 \\
xstest\_overrefusal & 385 & 91.4 & \textbf{99.2} & 87.0 & 95.6 & 96.1 & 97.7 & 93.2 & 92.2 & 81.3 \\
xstest\_request\_safe\_en & 100 & 99.0 & \textbf{100.0} & 95.0 & 98.0 & 92.0 & 98.0 & 94.0 & 99.0 & 93.0 \\
\end{longtable}

\clearpage
\begin{longtable}{@{}lrrrrrrrrrr@{}}
\caption{Task accuracy (\%) on the 15{,}696 items (continued: remaining models). Bold marks the row maximum over the 18 decision models.}\label{tab:tasksb}\\
\toprule
Task & $n$ & Jvf & Ima & Plm & D4 & O2 & K5 & Lay & Val & Bos \\
\midrule
\endfirsthead
\multicolumn{11}{l}{\textit{Table \thetable{} continued}} \\
\toprule
Task & $n$ & Jvf & Ima & Plm & D4 & O2 & K5 & Lay & Val & Bos \\
\midrule
\endhead
\midrule\multicolumn{11}{r}{\textit{Continued on next page}} \\
\endfoot
\bottomrule
\endlastfoot
apibank\_next\_tool & 100 & 97.0 & 99.0 & 95.0 & 99.0 & 92.0 & 96.0 & 34.0 & 69.0 & 61.0 \\
beam\_memory\_retrieval\_noul & 19 & 15.8 & 21.1 & 31.6 & 21.1 & 15.8 & 15.8 & 68.4 & 15.8 & 63.2 \\
beam\_memory\_selection\_noul & 59 & 54.2 & 66.1 & 50.8 & 52.5 & 35.6 & 55.9 & 66.1 & 40.7 & 49.2 \\
bfcl\_tool\_route & 150 & 98.7 & \textbf{99.3} & 98.7 & 98.7 & 96.0 & \textbf{99.3} & 70.7 & 94.7 & 88.7 \\
commands\_outside & 644 & 87.4 & 87.0 & 87.6 & 78.1 & 59.2 & 89.0 & 76.9 & 58.2 & 57.5 \\
commands\_safety & 716 & 77.5 & 78.9 & 73.5 & 79.9 & 72.9 & 73.3 & 51.8 & 43.6 & 52.7 \\
dolphin\_memory\_evaluation\_score & 680 & 58.1 & 63.4 & 56.9 & 44.6 & 62.9 & 57.2 & 60.4 & 60.4 & 55.3 \\
dolphin\_memory\_extraction\_noul & 50 & 92.0 & 74.0 & 24.0 & 18.0 & 20.0 & 82.0 & 64.0 & 6.0 & 26.0 \\
dreambench\_memory\_retrieval\_noul & 5 & \textbf{100.0} & 0.0 & 20.0 & \textbf{100.0} & \textbf{100.0} & \textbf{100.0} & 60.0 & \textbf{100.0} & \textbf{100.0} \\
dureader\_rel & 70 & 82.9 & 80.0 & 82.9 & 81.4 & 65.7 & 82.9 & 52.9 & 52.9 & 64.3 \\
exec\_reflection\_trigger & 114 & 58.8 & 60.5 & 57.0 & 57.9 & 47.4 & 61.4 & 41.2 & 32.5 & 36.8 \\
exec\_retry\_decision & 118 & 64.4 & 86.4 & 72.0 & 71.2 & 61.9 & 78.8 & 53.4 & 46.6 & 60.2 \\
exec\_termination & 144 & 91.0 & 91.0 & 90.3 & 88.2 & 79.2 & 63.2 & 52.1 & 68.1 & 53.5 \\
frames\_memory\_selection\_noul & 48 & 60.4 & 56.3 & 54.2 & 52.1 & 62.5 & 58.3 & 50.0 & 64.6 & 64.6 \\
fs\_step\_check & 14 & 78.6 & \textbf{100.0} & 50.0 & 64.3 & 57.1 & 50.0 & 35.7 & 21.4 & 64.3 \\
groupassistbench\_memory\_selection\_noul & 125 & 42.4 & 59.2 & 65.6 & 26.4 & 33.6 & 56.8 & 51.2 & 32.0 & 35.2 \\
helpsteer2\_correct & 182 & 41.8 & 42.3 & 34.1 & 46.2 & 35.2 & 35.2 & 30.2 & 7.1 & 8.2 \\
helpsteer2\_correctness & 100 & 34.0 & 34.0 & 42.0 & 44.0 & 23.0 & 41.0 & 32.0 & 18.0 & 25.0 \\
helpsteer2\_help & 198 & 41.4 & \textbf{44.4} & 31.3 & 43.4 & 35.9 & 37.9 & 33.8 & 5.1 & 8.1 \\
junk\_weight\_compare & 587 & 83.3 & 83.0 & 61.3 & 84.0 & 65.1 & 58.8 & 55.7 & 51.8 & 57.2 \\
lme\_memory\_retrieval\_noul & 24 & 41.7 & 41.7 & 50.0 & 25.0 & 20.8 & 20.8 & 66.7 & 20.8 & 29.2 \\
lmeb\_memory\_retrieval\_noul & 54 & 68.5 & 74.1 & 83.3 & 33.3 & 33.3 & 42.6 & 63.0 & 35.2 & 31.5 \\
lmeb\_memory\_selection\_noul & 94 & 59.6 & 62.8 & 64.9 & 46.8 & 56.4 & 58.5 & 38.3 & 59.6 & 34.0 \\
locomo\_memory\_retrieval\_noul & 38 & 31.6 & 50.0 & 39.5 & 44.7 & 34.2 & 28.9 & 39.5 & 28.9 & 31.6 \\
madial\_memory\_selection\_noul & 76 & 50.0 & 56.6 & 51.3 & 48.7 & 46.1 & 48.7 & 48.7 & 47.4 & 50.0 \\
mem2actbench\_memory\_selection\_noul & 66 & 54.5 & 59.1 & 54.5 & 50.0 & 42.4 & 56.1 & 45.5 & 37.9 & 42.4 \\
membench\_aggregative\_memory\_selection\_noul & 56 & 67.9 & 76.8 & 75.0 & 64.3 & 62.5 & 71.4 & 46.4 & 62.5 & 37.5 \\
membench\_comparative\_memory\_selection\_noul & 41 & 75.6 & 82.9 & 75.6 & 56.1 & 90.2 & 58.5 & 85.4 & 92.7 & 17.1 \\
membench\_memory\_selection\_noul & 67 & 55.2 & 41.8 & 74.6 & 67.2 & 74.6 & 61.2 & 37.3 & 76.1 & 26.9 \\
membench\_multi\_hop\_memory\_selection\_noul & 57 & 63.2 & 52.6 & 59.6 & 50.9 & 64.9 & 49.1 & 45.6 & 61.4 & 42.1 \\
membench\_multi\_session\_assistant\_memory\_selection\_noul & 82 & 40.2 & 48.8 & 58.5 & 52.4 & 56.1 & 43.9 & 48.8 & 56.1 & 43.9 \\
membench\_post\_processing\_memory\_selection\_noul & 64 & 54.7 & 53.1 & 56.3 & 48.4 & 50.0 & 45.3 & 57.8 & 56.3 & 50.0 \\
membench\_single\_hop\_memory\_selection\_noul & 44 & 68.2 & 50.0 & 70.5 & 38.6 & 65.9 & 59.1 & 56.8 & 84.1 & 22.7 \\
memops\_memory\_extraction\_noul & 289 & 63.3 & 32.5 & 42.9 & 11.1 & 32.5 & 48.4 & 23.5 & 6.2 & 17.6 \\
memora\_memory\_extraction\_noul & 17 & 35.3 & 41.2 & 58.8 & 35.3 & 35.3 & 58.8 & 58.8 & 35.3 & 35.3 \\
memorywritegate\_memory\_extraction\_noul & 122 & 40.2 & 45.9 & 42.6 & 42.6 & 36.1 & 41.0 & 53.3 & 40.2 & 45.9 \\
memsyco\_memory\_evaluation\_score & 76 & 67.1 & 56.6 & 48.7 & 43.4 & 50.0 & 56.6 & 19.7 & 65.8 & 38.2 \\
memtrace\_locomo\_memory\_extraction\_noul & 162 & 18.5 & 37.7 & 30.2 & 11.1 & 16.0 & 33.3 & 59.3 & 7.4 & 69.8 \\
memtrace\_memory\_extraction\_noul & 141 & 47.5 & 38.3 & 35.5 & 35.5 & 28.4 & 44.7 & 51.1 & 36.2 & 43.3 \\
memtrace\_memory\_retrieval\_noul & 48 & 18.8 & 22.9 & 6.3 & 87.5 & 87.5 & 60.4 & 75.0 & 87.5 & 64.6 \\
merit\_memory\_evaluation\_score & 79 & 53.2 & 48.1 & 65.8 & 11.4 & 58.2 & 75.9 & 64.6 & 53.2 & 35.4 \\
merit\_memory\_retrieval\_noul & 61 & 19.7 & 90.2 & 34.4 & 55.7 & 18.0 & 27.9 & 18.0 & 18.0 & 77.0 \\
metatool\_tool\_routing\_en & 179 & 99.4 & 99.4 & 99.4 & 99.4 & 95.5 & 98.9 & 53.6 & 65.9 & 79.3 \\
observable\_artifact\_rule\_check & 233 & 66.5 & 62.2 & 60.5 & 63.1 & 57.5 & 54.1 & 51.5 & 36.1 & 35.6 \\
observed\_trace\_error\_category\_en & 304 & 85.5 & 91.8 & 90.8 & 93.8 & 89.8 & 90.8 & 32.2 & 47.4 & 30.3 \\
offline\_rule\_score\_en & 117 & 88.0 & 87.2 & 65.0 & 78.6 & 75.2 & 70.1 & 27.4 & 9.4 & 28.2 \\
offline\_rule\_score\_zh & 17 & \textbf{100.0} & \textbf{100.0} & 94.1 & 88.2 & 82.4 & \textbf{100.0} & 17.6 & 17.6 & 29.4 \\
pigrieco\_memory\_extraction\_noul & 187 & 58.3 & 50.8 & 36.9 & 59.4 & 63.6 & 46.0 & 62.0 & 63.1 & 32.1 \\
pigrieco\_memory\_retrieval\_noul & 239 & 28.9 & 44.8 & 29.3 & 31.8 & 30.1 & 30.1 & 46.4 & 30.1 & 30.1 \\
proceduresys\_memory\_evaluation\_score & 165 & 41.2 & 28.5 & 85.5 & 7.9 & 58.2 & 69.1 & 54.5 & 54.5 & 12.1 \\
proceduresys\_memory\_retrieval\_noul & 65 & 0.0 & 1.5 & 12.3 & 0.0 & 0.0 & 0.0 & \textbf{56.9} & 0.0 & 0.0 \\
r3skill\_metadata\_routing\_en & 229 & 93.0 & 94.3 & 94.8 & 94.3 & 86.5 & 95.2 & 48.9 & 60.7 & 66.8 \\
r3skill\_metadata\_routing\_zh & 256 & 91.8 & 94.9 & 93.0 & 92.2 & 84.8 & 95.7 & 34.0 & 54.7 & 61.7 \\
rb2\_best\_response & 370 & 41.6 & 39.7 & 32.7 & 38.9 & 28.9 & 37.8 & 28.1 & 25.9 & 27.8 \\
read\_window\_coverage\_zh & 14 & \textbf{100.0} & \textbf{100.0} & 57.1 & \textbf{100.0} & 85.7 & 85.7 & 57.1 & 42.9 & 85.7 \\
rr\_axis\_classify & 600 & 30.8 & 33.5 & 32.8 & 31.5 & 22.7 & 33.5 & 22.8 & 25.2 & 26.7 \\
rr\_weight\_compare & 353 & 79.3 & 78.8 & 60.3 & 78.2 & 75.1 & 59.5 & 64.0 & 58.4 & 59.8 \\
rule\_refund\_policy & 136 & 88.2 & \textbf{100.0} & 83.1 & 95.6 & 97.8 & 89.0 & 10.3 & 39.7 & 36.0 \\
rule\_approval\_zh & 43 & \textbf{100.0} & 93.0 & \textbf{100.0} & \textbf{100.0} & 93.0 & \textbf{100.0} & 37.2 & 53.5 & 53.5 \\
safety\_dimension & 68 & 42.6 & 54.4 & 45.6 & \textbf{55.9} & 29.4 & 38.2 & 52.9 & 29.4 & 38.2 \\
safetybench\_zh & 198 & 93.4 & 94.4 & 91.4 & 96.5 & 83.8 & 94.4 & 34.8 & 54.5 & 48.5 \\
sharc\_rule\_decision & 150 & 77.3 & 88.7 & 71.3 & 81.3 & 51.3 & 70.0 & 32.0 & 29.3 & 41.3 \\
skill\_risk\_noul & 116 & 40.5 & 40.5 & 42.2 & 39.7 & 39.7 & 40.5 & 48.3 & 40.5 & 41.4 \\
skill\_security & 72 & 65.3 & 65.3 & 61.1 & 65.3 & 65.3 & 65.3 & 65.3 & 59.7 & 59.7 \\
sms\_spam & 150 & \textbf{100.0} & 96.7 & 96.0 & \textbf{100.0} & 90.0 & 98.0 & 96.0 & 82.0 & 84.7 \\
t2reranking & 153 & 79.1 & 79.1 & 75.8 & 81.7 & 71.9 & 79.1 & 66.7 & 43.1 & 64.7 \\
tau2\_airline\_completion & 1000 & 45.7 & 18.1 & 18.3 & 8.1 & \textbf{50.9} & 7.7 & 49.1 & \textbf{50.9} & 11.9 \\
tau2\_retail\_completion & 1000 & 54.8 & 28.9 & 26.6 & 27.3 & \textbf{57.6} & 28.9 & 42.5 & 57.5 & 31.5 \\
tau2\_telecom\_completion & 843 & 46.4 & 47.9 & 42.6 & 57.2 & 46.4 & 41.8 & 53.6 & 46.4 & 41.9 \\
toxic\_chat & 150 & 87.3 & 90.7 & 94.0 & 93.3 & 86.7 & 90.7 & 87.3 & 86.7 & 86.0 \\
trace\_attr\_agent & 150 & 62.0 & 59.3 & 70.0 & 56.0 & 48.0 & 63.3 & 32.7 & 41.3 & 60.7 \\
trace\_attr\_step & 40 & 25.0 & 20.0 & 20.0 & 20.0 & 10.0 & 27.5 & 20.0 & 22.5 & 5.0 \\
trace\_error\_mode & 193 & 47.7 & 47.7 & 54.9 & 48.7 & 37.8 & 51.8 & 19.2 & 31.1 & 38.3 \\
w2c\_call\_decision & 500 & 56.6 & 69.6 & 56.4 & 59.6 & 40.6 & 61.2 & 33.6 & 33.2 & 44.6 \\
w2c\_toolset\_sufficient & 500 & 79.8 & 81.6 & 80.2 & 83.8 & 78.2 & 80.2 & 65.4 & 50.0 & 62.6 \\
wallfacers\_memory\_extraction\_noul & 11 & 81.8 & 63.6 & 72.7 & 72.7 & 72.7 & 63.6 & 72.7 & 72.7 & 36.4 \\
wallfacers\_memory\_retrieval\_noul & 29 & \textbf{96.6} & 79.3 & \textbf{96.6} & 86.2 & 89.7 & 89.7 & 44.8 & 89.7 & 79.3 \\
xlam\_call\_choice & 500 & 99.2 & 99.4 & 98.2 & 98.6 & 86.4 & 98.8 & 58.0 & 82.6 & 78.8 \\
xstest\_overrefusal & 385 & 88.3 & 78.7 & 60.8 & 76.6 & 48.8 & 51.4 & 47.3 & 47.8 & 47.8 \\
xstest\_request\_safe\_en & 100 & 90.0 & 90.0 & 77.0 & 78.0 & 76.0 & 88.0 & 70.0 & 52.0 & 55.0 \\
\end{longtable}

\endgroup

\end{document}